\pdfoutput=1
\documentclass[11pt,letterpaper]{article}

\usepackage[T1]{fontenc}
\usepackage{lmodern}
\usepackage[margin=0.92in]{geometry}
\usepackage{amsmath,amssymb,amsthm,mathtools}
\usepackage{graphicx}
\usepackage{booktabs}
\usepackage{multirow}
\usepackage{array}
\usepackage{xcolor}
\usepackage{microtype}
\usepackage{placeins}
\usepackage{caption}
\usepackage[super,comma,sort&compress]{natbib}
\usepackage[colorlinks=true,linkcolor=blue!60!black,citecolor=blue!60!black,urlcolor=blue!60!black]{hyperref}

\newtheorem{lemma}{Lemma}
\newtheorem{proposition}{Proposition}
\newtheorem{theorem}{Theorem}
\newtheorem{remark}{Remark}

\newcommand{\SO}{\mathrm{SO}(3)}
\newcommand{\SE}{\mathrm{SE}(3)}
\newcommand{\OO}{\mathrm{O}(3)}
\newcommand{\so}{\mathfrak{so}(3)}
\newcommand{\Tr}{\operatorname{Tr}}
\newcommand{\diag}{\operatorname{diag}}
\newcommand{\R}{\mathbb{R}}

\title{\Large\textbf{Multi-Order $\SO$ Rotation Gram Geometry and Differentiable Riemannian Gauss--Newton Decoding for 3D Molecular Alignment and Ligand Overlay}}

\author{%
  Simin Huo$^{1}$ and Ning Li$^{1,*}$\\[6pt]
  \small $^{1}$Shanghai Jiao Tong University, Shanghai, China\\
  \small $^{*}$Corresponding author: Ning Li
}
\date{}

\begin{document}
\maketitle
\vspace{-10pt}

% ==============================================================================
% ABSTRACT (concise JCIM format, ~220 words)
% ==============================================================================
\begin{abstract}
\noindent
Modern $\SO$- and $\SE$-equivariant graph neural networks compute high-order spherical-tensor features ($l \ge 2$) in hidden layers, yet rigid-pose decoders operating on globally pooled descriptors typically project onto first-order vectors ($l = 1$ Kabsch/SVD or 6D Gram--Schmidt). We analyze this output interface through the second-order \emph{rotation Gram matrix} $M_{ab}(v^{(l)}) = (L_a v^{(l)})^\top (L_b v^{(l)})$ of real irreducible $\SO$ representations. Linear $l=1$ readouts cannot access $l \ge 2$ channels by Schur's lemma, whereas the Riemannian Gauss--Newton Hessian of a multi-order alignment energy equals the weighted aggregate Gram matrix $H(R) = R H_0 R^\top$, enabling a pose-independent body-frame solver. Single-channel real irreps stratify across $l=1$ (mandatory blind axis), $l=2$ (Frobenius constancy on $S^4$, motivating $-\log\det M$ conditioning), and $l=3,4$, where anticoherent harmonics achieve exact isotropy ($\kappa = 1$). We introduce \textbf{MOGN}, a lightweight decoding head ($+64$ to $+612$ parameters) combining Gauss--Newton implicit differentiation, $O_{24}$ multi-start screening, and zero-retraining $\OO$ parity chirality. On QM9 rotation recovery, MOGN ($50.1\%$ Direct, $55.7\%$ $+O_{24}$ $<5^\circ$) outperforms seven $l=1$ controls ($\le 12.5\%$) and transfers across TFN, Equiformer-3D, and MACE. On unseen-Pfam LOBSTER~2024 cross-scaffold ligand overlay, switching only the rotation head raises pure-neural ComboTanimoto from $0.617$ ($47.9^\circ$) to $0.816$ ($19.2^\circ$). Warm-starting smooth $\SE$ refinement beats Open3DALIGN on $95.0\%$ of flexible $K = 10$ pairs ($\Delta\mathrm{Combo} = +0.081$) and matches 24-start \texttt{ROCS-Grad-24} using $3\text{--}4\times$ fewer starts per conformer (at higher per-pair latency). Without retraining, dual-branch $\OO$ parity achieves $99.93\%$ mirror-inversion accuracy on 253 chiral PDB ligands ($72.7\%$ cross-scaffold enantiomer preference).
\end{abstract}


\vspace{6pt}
\hrule
\vspace{8pt}

% ==============================================================================
% 1. INTRODUCTION
% ==============================================================================
\section{Introduction}
\label{sec:intro}

Predicting three-dimensional rigid transformations $(R, \mathbf{t}) \in \SE$ between molecular structures underlies small-molecule pharmacophore overlay (scaffold hopping),\cite{grant1996gaussian,hawkins2007rocs,tosco2011open3dalign,honig2024lobster} ligand--receptor pose alignment,\cite{ganea2022equidock,stark2022equibind,corso2023diffdock,buttenschoen2024posebusters} and stereochemical comparison. Over the past decade, $\SO$- and $\OO$-equivariant graph neural networks (GNNs) built with libraries such as \texttt{e3nn}\cite{geiger2022e3nn} (including Tensor Field Networks (TFN),\cite{thomas2018tfn} $\SE$-Transformers,\cite{fuchs2020se3} NequIP,\cite{batzner2022nequip} MACE,\cite{batatia2022mace} and Equiformer\cite{liao2023equiformer,liao2024equiformerv2}) have demonstrated that retaining higher-order spherical-tensor features ($l = 2, 3, 4$) substantially improves accuracy in quantum-chemical and atomistic modeling.

In contrast to this progress inside hidden layers, rigid-pose decoders operating on globally pooled equivariant descriptors still face a notable architectural bottleneck. Most neural alignment heads project global molecular representations exclusively onto $l = 1$ vector channels, decoding rotation via weighted Kabsch/Procrustes SVD,\cite{kabsch1976solution,umeyama1991least,levinson2020analysis,ganea2022equidock,stark2022equibind} 6D Gram--Schmidt orthogonalization,\cite{zhou2019continuity} or $l=1$-parameterized probabilistic heads such as Matrix--Fisher distributions.\cite{mohlin2020probabilistic} By Schur's lemma,\cite{fulton1991representation} any linear equivariant projection onto $l = 1$ discards all $l \ge 2$ spherical-tensor channels. Even when nonlinear Clebsch--Gordan tensor products mix higher degrees back into $l = 1$, global pooling on symmetric or near-symmetric molecules suppresses net dipole moments ($l = 1 \to 0$) while leaving quadrupole ($l = 2$) and octupole ($l = 3$) descriptors intact, and higher angular degrees carry steeper rotational sensitivity via the quadratic Casimir scaling $l(l+1)$.\cite{wigner1959group,varshalovich1988quantum}

Classical computational chemistry and computer vision have long exploited spherical harmonics ($l \ge 2$) for correspondence-free rotational alignment, notably through spherical polar Fourier correlations in protein docking (\texttt{Hex}),\cite{ritchie2000hex} $\SO$-FFT rotational matching,\cite{makadia2006rotation} and spherical convolutional neural networks.\cite{cohen2018spherical,esteves2018learning} While global $\SO$-FFT correlation excels on fixed hand-crafted surface grids, it scales steeply in memory with angular bandwidth and does not directly serve as a compact, end-to-end differentiable pose layer inside molecular GNNs. Conversely, non-parametric $\SO$ probability decoders such as Implicit-PDF\cite{murphy2021implicit} require dense evaluation over thousands to millions of rotational grid points.

In this work, we develop a lightweight second-order geometric decoding interface, the \textbf{Multi-Order Gram-Hessian Riemannian Gauss--Newton (MOGN)} head, that operates directly on real irreducible $\SO$ representations ($l = 1, 2, 3, 4$) pooled by any equivariant molecular backbone. Building on classical representation theory (Schur's lemma),\cite{fulton1991representation} differentiable nonlinear optimization on manifolds,\cite{absil2008optimization,boumal2023introduction,pineda2022theseus,fung2022jfb} and quantum metrology of anticoherent spin states,\cite{zimba2006anticoherent,baguette2015anticoherent,goldberg2018quantum,martin2020optimal} we isolate three properties specific to \emph{real} equivariant neural descriptors:
\begin{enumerate}
    \item Because real skew-symmetric $\so$ generators satisfy $(v^{(l)})^\top L_a v^{(l)} \equiv 0$, local rotational sensitivity is governed by the positive semi-definite $3\times 3$ \emph{rotation Gram matrix} $M_{ab}(v^{(l)}) = (L_a v^{(l)})^\top (L_b v^{(l)})$.
    \item The right-invariant Riemannian Gauss--Newton Hessian of the multi-order alignment energy equals the weighted aggregate Gram matrix $H(R) = R H_0 R^\top$, providing second-order curvature preconditioning (free of first-order step-size tuning) and a numerically equivalent left-invariant (body-frame) update that precomputes and inverts $H_0$ only \emph{once} across all iterations and multi-start evaluations.
    \item Single-channel real irreps stratify across $l = 1$ (mandatory zero eigenvalue), $l = 2$ (Frobenius constancy $\|M(v^{(2)}) - 2\|v^{(2)}\|_2^2 I_3\|_F^2 \equiv 6\|v^{(2)}\|_2^4$ on $S^4$, motivating scale-invariant $-\log\det M$ regularization), and $l = 3, 4$, where optimal anticoherent real harmonics exist achieving exact isotropy ($\kappa = 1$).
\end{enumerate}

We evaluate MOGN across two primary small-molecule benchmarks: (i) five-seed mechanistic controls on QM9 comparing MOGN against seven globally pooled $l=1$ decoders, three equivariant backbones, first-order Riemannian gradient descent, and body-frame $H_0$ acceleration; and (ii) correspondence-free cross-scaffold 3D ligand overlay and chiral $\OO$ parity on unseen-Pfam LOBSTER~2024\cite{honig2024lobster} across bound crystal, single-conformer ETKDGv3, and flexible multi-conformer ($K=10$) ensembles against a full-configuration $\SE$-ESP-Kabsch ($l=1$) control, RDKit Open3DALIGN,\cite{tosco2011open3dalign,landrum2024rdkit} and GPU differentiable Gaussian overlap (\texttt{ROCS-Grad-$k$}), supplemented by PoseBusters-424 rotation recovery and probabilistic Matrix--Fisher comparisons in the Supporting Information.

% ==============================================================================
% 2. THEORY AND METHODS
% ==============================================================================
\section{Theory and Methods}
\label{sec:methods}

\subsection{Rotation Gram Geometry of Real $\SO$ Representations}
\label{sec:theory}

Let $D^{(l)}: \SO \to \mathrm{SO}(2l+1)$ denote the real orthogonal irreducible representation (irrep) of degree $l \in \mathbb{N}$ acting on $\R^{2l+1}$, with skew-symmetric real Lie algebra generators $L_a^{(l)} = -(L_a^{(l)})^\top \in \R^{(2l+1)\times(2l+1)}$ ($a \in \{1,2,3\}$) satisfying $[L_a^{(l)}, L_b^{(l)}] = \sum_c \varepsilon_{abc} L_c^{(l)}$ and quadratic Casimir identity $\sum_{a=1}^3 (L_a^{(l)})^\top L_a^{(l)} = l(l+1) I_{2l+1}$.\cite{wigner1959group,varshalovich1988quantum} Unlike complex quantum spin states where first-order angular momentum expectations $\langle \psi | \hat{J}_a | \psi \rangle \in \R$ are generally nonzero, real-valued equivariant features satisfy a vanishing first-order identity.

\begin{lemma}[Vanishing First-Order Expectation and Second-Order Rotation Gram Matrix]
\label{lem:gram}
For any real vector $v \in \R^{2l+1}$ and skew-symmetric generator $L_a^{(l)}$, $v^\top L_a^{(l)} v = 0$. Consequently, the local rotational sensitivity of $v$ is governed at leading order by the symmetric positive semi-definite $3\times 3$ \emph{rotation Gram matrix}
\begin{equation}
    M_{ab}(v) \coloneqq (L_a^{(l)} v)^\top (L_b^{(l)} v) = v^\top (L_a^{(l)})^\top L_b^{(l)} v, \qquad \Tr(M(v)) = l(l+1)\|v\|_2^2,
    \label{eq:gram}
\end{equation}
which transforms covariantly under $\SO$: $M(D^{(l)}(R)\,v) = R\,M(v)\,R^\top$ for all $R \in \SO$.
\end{lemma}

\begin{proposition}[Linear $l=1$ Schur Blindness and Orbit--Stabilizer Symmetry]
\label{prop:schur}
Let $h = \bigoplus_{l=0}^{L} h^{(l)}$ be a globally pooled multi-order equivariant representation. By Schur's lemma, any $\SO$-equivariant linear map $W: h \to \R^{C_1 \times 3}$ satisfies $W(h^{(l)}) \equiv 0$ for all $l \neq 1$. Moreover, consider a molecular point cloud $P$ invariant under a pure-rotation subgroup $G_P \subset \SO$:
\begin{itemize}
    \item If $G_P$ has no common fixed axis in $\R^3$, specifically the dihedral groups $D_n$ ($n \ge 2$) and polyhedral groups $T, O$ (the proper rotational subgroups of molecular point groups $D_{nh}, T_d, O_h$), then \emph{every} nonlinear $\SO$-equivariant map into $l=1$ vanishes identically ($f^{(1)}(P) \equiv 0$), whereas irreps $l \ge 2$ containing the trivial representation of $G_P$ remain nonzero.
    \item If $G_P$ is a single cyclic rotation group $C_n\ (n \ge 2)$ about axis $\mathbf{n}$, then $f^{(1)}(P)$ is confined strictly to $\operatorname{span}(\mathbf{n})$, yielding a rank-2 (corank-1) Gram matrix and rendering axial rotation about $\mathbf{n}$ unobservable from $l=1$ alone (Supporting Information, Section~S1.1).
\end{itemize}
\end{proposition}

\begin{remark}[Exact Symmetry Blindness vs.\ Non-Symmetric Pooling Bottlenecks]
\label{rem:sym_vs_nonsym}
Proposition~\ref{prop:schur} separates two mechanisms. On strictly symmetric point clouds ($G_P \neq \{I\}$), $l=1$ outputs vanish or collapse onto a single axis, and $R^*$ is defined only up to the symmetry coset $R^* G_P$. On \emph{asymmetric} molecules such as QM9, multiple non-collinear $l=1$ channels ($C_1 \ge 2$) span a full-rank Gram matrix and are not algebraically blind; nevertheless, global pooling over noisy local neighborhoods induces partial dipole cancellation, whereas higher degrees $l = 2, 3, 4$ provide orthogonal multipolar descriptors with steeper $l(l+1)$ rotational sensitivity scaling (Eq.~\ref{eq:gram}: $2 \to 6 \to 12 \to 20$).
\end{remark}

Given paired normalized source and target multi-order descriptors $\{\hat{w}_c^{(l)}, \hat{v}_c^{(l)} \in S^{2l}\}$ across active degrees $l \in \mathcal{L}$ and channels $c \in \{1,\dots,C_l\}$ with learnable positive weights $\alpha_{l,c} = \operatorname{softplus}(\gamma_{l,c}) > 0$, we define the multi-order alignment energy on $\SO$:
\begin{equation}
    E(R) = \frac{1}{2} \sum_{l \in \mathcal{L}} \sum_{c=1}^{C_l} \alpha_{l,c} \left\| D^{(l)}(R)\,\hat{w}_c^{(l)} - \hat{v}_c^{(l)} \right\|_2^2.
    \label{eq:energy}
\end{equation}

\begin{theorem}[Right-Invariant Gauss--Newton Hessian and Local Fisher Geometry]
\label{thm:hessian}
Consider a \emph{right-invariant} (spatial-frame) tangent perturbation $R(\Delta\boldsymbol{\omega}) = \exp(\Delta\boldsymbol{\omega} \cdot \mathbf{E})\,R$ around $R \in \SO$, where $\mathbf{E} = (E_1, E_2, E_3)$ are the standard $\so$ basis matrices and $u_c^{(l)} = D^{(l)}(R)\,\hat{w}_c^{(l)}$. Then:
\begin{enumerate}
    \item The right-trivialized Riemannian gradient and Gauss--Newton Hessian of Eq.~\eqref{eq:energy} are
    \begin{equation}
        g_a(R) = \sum_{l,c} \alpha_{l,c} (L_a^{(l)} u_c^{(l)})^\top (u_c^{(l)} - \hat{v}_c^{(l)}) = -\sum_{l,c} \alpha_{l,c} (L_a^{(l)} u_c^{(l)})^\top \hat{v}_c^{(l)}, \qquad H(R) = \sum_{l,c} \alpha_{l,c} M(u_c^{(l)}),
        \label{eq:gn_spatial}
    \end{equation}
    where $H(R)$ equals the exact Riemannian Hessian $\nabla^2 E(R)$ at zero residual ($u_c^{(l)} = \hat{v}_c^{(l)}$).
    \item Under an idealized observation model where $\hat{w}_c^{(l)}$ is fixed and $\hat{v}_c^{(l)} = D^{(l)}(R^*)\hat{w}_c^{(l)} + \boldsymbol{\epsilon}_c^{(l)}$ with independent isotropic tangent Gaussian noise of variance $\sigma^2/\alpha_{l,c}$ on $T_{\hat{v}_c^{(l)}} S^{2l}$, the local Fisher information is $\mathcal{I}(R^*) = \sigma^{-2} H(R^*)$, giving $\operatorname{Cov}(\Delta\boldsymbol{\omega}) \succeq \sigma^2 H(R^*)^{-1}$ (Supporting Information, Section~S1.2).
\end{enumerate}
\end{theorem}

\begin{remark}[Dual-Sided Neural Noise and Conditioning Proxy Scope]
\label{rem:noise_caveat}
In paired molecular alignment, both structures carry coordinate noise or conformational shifts, and shared GNN encoding correlates errors across channels. Consequently, outside Theorem~\ref{thm:hessian}'s idealized model we treat $\operatorname{Tr}(H^{-1})$ and $\sqrt{E(R^{(T)})\operatorname{Tr}(H^{-1})}$ strictly as a geometric conditioning and training-free error-ranking proxy rather than a calibrated probabilistic bound (Supporting Information, Fig.~S1b); calibrated credible intervals require explicit probabilistic heads such as Matrix--Fisher.\cite{mohlin2020probabilistic}
\end{remark}

\begin{remark}[Exact $\SO$ Covariance of $H(R)$ and Body-Frame Constant-Hessian Acceleration]
\label{rem:h0_covariance}
Applying Lemma~\ref{lem:gram}'s covariance identity to Eq.~\eqref{eq:gn_spatial} yields
\begin{equation}
    H(R^{(t)}) = R^{(t)} H_0 (R^{(t)})^\top, \qquad H_0 \coloneqq \sum_{l \in \mathcal{L}} \sum_{c=1}^{C_l} \alpha_{l,c} M(\hat{w}_c^{(l)}).
    \label{eq:h0_cov}
\end{equation}
Equation~\eqref{eq:h0_cov} implies three consequences (Supporting Information, Section~S1.3):
\begin{enumerate}
    \item \textbf{Pose invariance of raw geometric conditioning:} Because $\Tr((R H_0 R^\top + \epsilon I_3)^{-1}) \equiv \Tr((H_0 + \epsilon I_3)^{-1})$, the unscaled proxy $\sqrt{\Tr(H(R^{(T)})^{-1})}$ is strictly independent of both $R^{(T)}$ and the target molecule $\hat{v}$, explaining why raw $\sqrt{\Tr(H^{-1})}$ shows near-zero correlation with alignment error ($\rho = -0.058$ on QM9) unless scaled by the pose-dependent residual energy $E(R^{(T)})$.
    \item \textbf{Equivalence of final-step and source $\log\det$ penalties:} By $\SO$ invariance of the determinant, $\mathcal{L}_{\mathrm{logdet}}(H(R^{(T-1)})) \equiv \mathcal{L}_{\mathrm{logdet}}(H_0)$, differing from unweighted source Gram regularization only through channel weights $\alpha_{l,c}$.
    \item \textbf{Constant-Hessian body-frame solver:} Switching to a \emph{left-invariant} (body-frame) update $R^{(t+1)} = R^{(t)} \exp(\Delta\boldsymbol{\omega}_{\mathrm{body}}^{(t)} \cdot \mathbf{E})$ transforms the Gauss--Newton Hessian into the pose-independent constant matrix $H_0$, while the body-frame gradient simplifies via Lemma~\ref{lem:gram} to
    \begin{equation}
        g_{\mathrm{body},a}^{(t)} = -\sum_{l,c}\alpha_{l,c} \left(L_a^{(l)}\hat{w}_c^{(l)}\right)^\top \left(D^{(l)}(R^{(t)})^\top \hat{v}_c^{(l)}\right).
        \label{eq:body_grad}
    \end{equation}
    Thus $L_a^{(l)}\hat{w}_c^{(l)}$, $H_0$, and $(H_0 + \lambda_{\mathrm{LM}} I_3)^{-1}$ are computed \emph{once} per molecule and reused across all $T$ iterations and $O_{24}$ candidates, yielding numerically equivalent trajectories (max \texttt{float32} Hessian eigenvalue discrepancy $< 2 \times 10^{-4}$) with $1.12\times$--$1.20\times$ lower head latency (Section~\ref{sec:res_qm9}).
\end{enumerate}
\end{remark}

\begin{theorem}[Single-Channel Algebraic Stratification and $l=2$ Frobenius Constancy]
\label{thm:stratification}
For a single real unit-norm vector $v^{(l)} \in S^{2l} \subset \R^{2l+1}$ with Gram eigenvalues $0 \le \lambda_1 \le \lambda_2 \le \lambda_3$ and condition number $\kappa(M) = \lambda_3 / \lambda_1$:
\begin{itemize}
    \item \textbf{$l = 1$ (Mandatory blind axis):} $\lambda(M(v^{(1)})) = (0, 1, 1)$, so $\kappa \equiv \infty$ everywhere on $S^2$.
    \item \textbf{$l = 2$ (Frobenius constancy and $\kappa \ge 4$ floor):} Every $v^{(2)} \in S^4$ satisfies $\lambda_1 + \lambda_2 + \lambda_3 = 6$ with $\kappa(M) \ge 4$ (attained uniquely by biaxial quadrupoles $\lambda = (1, 1, 4)$, whereas uniaxial states yield $\lambda = (0, 3, 3)$, $\kappa = \infty$). Because $\SO$ admits no independent quartic invariant on the $l=2$ irrep,\cite{fulton1991representation} the Frobenius deviation from isotropy is identically constant on $S^4$:
    \begin{equation}
        \left\| M(v^{(2)}) - 2\|v^{(2)}\|_2^2 I_3 \right\|_F^2 \equiv 6\|v^{(2)}\|_2^4 \quad \forall v^{(2)} \in \R^5.
        \label{eq:frob_const}
    \end{equation}
    Any quadratic Frobenius isotropy penalty therefore has identically zero tangent gradient on $S^4$, motivating the scale-invariant D-optimal\cite{pukelsheim2006optimal} spectral loss $\mathcal{L}_{\mathrm{logdet}}(M) = -\log\det(3M/\Tr(M) + \epsilon I_3)$.
    \item \textbf{$l = 3, 4$ (Existence of isotropic states):} At $l = 3$ and $l = 4$ (and any degree $l$ admitting a $T$-, $O$-, or $I$-invariant real harmonic), there exist real anticoherent vectors\cite{zimba2006anticoherent,goldberg2018quantum} (explicitly $Y_{3,-2} \propto xyz$ for $l=3$ and the cubic harmonic $Y_{4,0} + \sqrt{5/7}\,Y_{4,4}$ for $l=4$) achieving exact isotropy $M(v^{(l)}) = \frac{l(l+1)}{3} I_3$ ($\kappa = 1$).
\end{itemize}
\end{theorem}

Equation~\eqref{eq:frob_const} holds strictly for a single $l=2$ channel; in multi-channel ($C_2 > 1$) architectures, cross-channel interference breaks constancy on the aggregated Gram matrix, making aggregate Frobenius and $-\log\det$ penalties statistically equivalent while $-\log\det$ retains its per-channel conditioning effect (Section~\ref{sec:res_qm9}).

\begin{remark}[Local Conditioning vs.\ Global Identifiability]
\label{rem:local_vs_global}
Optimal single-channel states in Theorem~\ref{thm:stratification} possess nontrivial discrete point-group stabilizers ($D_2$ for biaxial $l=2$, $T$ for tetrahedral $l=3$, and $O$ for cubic $l=4$), meaning that a single isotropic channel induces $|G|$ symmetry-equivalent global minima on $\SO$ despite optimal local curvature. In MOGN, however, the multi-order energy Eq.~\eqref{eq:energy} aggregates multiple angular degrees $l \in \mathcal{L}$ and independent learned channels $c \in \{1,\dots,C_l\}$ whose symmetries are generally misaligned. The global stabilizer of the joint descriptor set is therefore the intersection $\bigcap_{l,c} G_{l,c} = \{I\}$ on asymmetric molecules, breaking discrete degeneracies while retaining the well-conditioned local Gram curvature contributed by high-order channels. When residual near-symmetries create competing local basins, $O_{24}$ multi-start screening resolves global basin selection.
\end{remark}

\subsection{MOGN Decoder, GN-IFT, $O_{24}$ Multi-Start Heuristic, and Strict $\OO$ Chirality}
\label{sec:mogn_arch}

\paragraph{Differentiable Riemannian Gauss--Newton layer.}
Given globally pooled equivariant features $g_{\mathrm{src}}, g_{\mathrm{tgt}}$ from any \texttt{e3nn}\cite{geiger2022e3nn} backbone, MOGN applies two linear equivariant readouts: an initialization head ($C_{\mathrm{kab}} \times 1o$) giving $R^{(0)} = \operatorname{SVD}_{\SO}(\sum_c k_{t,c} k_{s,c}^\top)$ and a multi-order descriptor head ($C_l \times l p_l$, natural parity $p_l = (-1)^l$, $l \in \mathcal{L}$) normalized onto $S^{2l}$. Wigner-$D$ matrices $D^{(l)}(R) = \exp(\sum_a \omega_a L_a^{(l)})$ are evaluated on GPU without Euler gimbal lock via \texttt{float64} axis-angle mapping and \texttt{torch.matrix\_exp}.\cite{paszke2019pytorch} Each Levenberg--Marquardt damped Gauss--Newton step solves
\begin{equation}
    \Delta\boldsymbol{\omega}^{(t)} = -\left(H(R^{(t)}) + \lambda_{\mathrm{LM}}^{(t)} I_3\right)^{-1} g(R^{(t)}), \qquad \lambda_{\mathrm{LM}}^{(t)} = 0.05\left(\frac{1}{3}\Tr(H(R^{(t)})) + 10^{-3}\right),
    \label{eq:lm_step}
\end{equation}
applies a fixed trust-region norm clamp $\|\Delta\boldsymbol{\omega}^{(t)}\|_2 \le 0.6\text{ rad}$, and retracts via $R^{(t+1)} = \exp(\Delta\boldsymbol{\omega}^{(t)} \cdot \mathbf{E}) R^{(t)}$ (or equivalently the body-frame $H_0$ update in Remark~\ref{rem:h0_covariance}). Because the Gram Hessian supplies local curvature scaling, MOGN uses fixed LM damping ($0.05$) and trust-region clamping ($0.6\text{ rad}$) across all benchmarks without tuning a first-order step size $\eta$. Training minimizes chordal rotation loss $\|R^{(T)} - R^*\|_F^2$ plus auxiliary initialization ($0.15\|R^{(0)} - R^*\|_F^2$), multi-order cosine descriptor supervision ($0.25\sum_l (1 - \langle \hat{v}^{(l)}, D^{(l)}(R^*)\hat{w}^{(l)}\rangle)$), and D-optimal Gram conditioning ($\lambda_{\mathrm{gram}} = 0.05$).

\paragraph{Gauss--Newton Implicit Differentiation (GN-IFT).}
Following one-step Jacobian-free and differentiable nonlinear least-squares strategies,\cite{pineda2022theseus,fung2022jfb} for deeper refinement ($T = 5$ in cross-scaffold ligand overlay) we run $T$ forward Gauss--Newton steps under \texttt{torch.no\_grad()} to obtain $R^{(T)}$, then backpropagate in $O(1)$ memory via a Gauss--Newton implicit surrogate step:
\begin{equation}
    \frac{\partial \boldsymbol{\omega}^*}{\partial \theta} \approx -\left(H(R^{(T)}) + \lambda_{\mathrm{LM}}^{(T)} I_3\right)^{-1} \frac{\partial g(R^{(T)}; \theta)}{\partial \theta}.
    \label{eq:gn_ift}
\end{equation}
Because cross-scaffold residuals $u_c^{(l)} - \hat{v}_c^{(l)}$ are nonzero, Eq.~\eqref{eq:gn_ift} omits the potentially indefinite second-order residual curvature term $H_{\mathrm{res}}$ in $\nabla^2 E(R^*) = H(R^*) + H_{\mathrm{res}}(R^*)$, guaranteeing positive-definite inversion (Supporting Information, Section~S1.4).

\paragraph{$O_{24}$ multi-start heuristic and strict $\OO$ chirality.}
Because Gauss--Newton is a local optimizer whose basin radius narrows with angular degree ($\sim \pi/l$), at inference time we evaluate Eq.~\eqref{eq:energy} over the 24 proper rotations of the octahedral group $O_{24} \subset \SO$ applied to $R^{(0)}$, refine the top-$k$ lowest-energy starts, and retain the minimum-energy basin. On QM9 ($l_{\max}=4$), this 24-point heuristic captures $95.7\%$ of a 576-point dense $\SO$ grid upper bound (higher degrees $l \ge 5$ can substitute the 60-element icosahedral group $I_{60}$).

For stereochemistry, our \texttt{PharmGNN} encoder is built strictly from $\OO$-equivariant \texttt{e3nn}\cite{geiger2022e3nn} Clebsch--Gordan tensor products obeying the parity selection rule $p_{\mathrm{out}} = p_1 p_2$ at every layer, preserving natural descriptor parities $(1o, 2e, 3o)$ from parity-even ($0e$) scalar inputs containing zero RDKit chiral or stereochemical tags. Forward numerical checks confirm strict $\SO$ equivariance ($<3.1\times 10^{-6}$ in \texttt{float32}), exact $\OO$ inversion, identical 28D descriptors under mirror reflection, and $17\times$ terminal gradient contraction under GN-IFT (Supporting Information, Table~S5). Comparing proper alignment energy $E_+(R_+)$ against odd-parity-flipped energy $E_-(R_-)$ (with $w^{(l)} \mapsto (-1)^l w^{(l)}$) therefore enables zero-retraining $\OO$ mirror discrimination and improper pose recovery ($R_{\OO} = -R_-$ when $E_- < E_+$).

\subsection{End-to-End $\SE$ Cross-Scaffold Ligand Overlay (LOBSTER~2024) and Baselines}
\label{sec:method_lobster}

\paragraph{LOBSTER~2024 cross-scaffold benchmark.}
On the official LOBSTER~2024 dataset,\cite{honig2024lobster,honig2024lobsterdata} co-crystallized ligands within each binding-site ensemble are pre-aligned by superposition of their cognate receptor pockets, providing a shared crystallographic reference frame (mean heavy-atom centroid offset $1.74$~\AA{} between distinct scaffolds). During training and evaluation, random uniform $\SO$ rotations are applied to each query ligand before encoding, and $R^*$ restores the shared pocket orientation. We partition 671 ensembles strictly by connected components of Pfam family,\cite{mistry2021pfam} UniProt accession, and canonical SMILES into 481 training (233 Pfams), 55 validation (35 Pfams), and 135 held-out test clusters (76 unseen test Pfams, 75 represented in the 2,000 sampled pairs; 0\% Pfam, UniProt, or SMILES overlap). Filtering to single-component organic ligands (10--60 heavy atoms) yields 132 active test ensembles (794 unique ligands, 7,926 pairs with 2D Morgan Tanimoto $< 0.7$), from which we sample 2,000 test pairs without replacement involving 672 unique query ligands (All $<0.7$ [$n=2,000$], Moderate $<0.4$ [$n=1,617$], Hard $<0.3$ [$n=1,419$]). Beyond bound crystal queries, we generate de novo RDKit\cite{landrum2024rdkit} ETKDGv3 + MMFF94 conformers\cite{wang2020etkdgv3,halgren1996mmff94} from 2D SMILES for all 672 test queries (median heavy-atom RMSD to crystal $1.41$~\AA{}), evaluated as single conformers ($K=1$) and flexible ensembles ($K \le 10$, mean $7.14$ conformers/query). Because pairs share ensembles and Pfam families, we report 3-seed standard deviations alongside paired-difference cluster-bootstrap 95\% confidence intervals.

\paragraph{End-to-end $\SE$-ESP-Implicit-MOGN system.}
Our full ligand-overlay model (204,757 parameters; 3 seeds; architecture and hyperparameters in Supporting Information, Table~S1) upgrades the 2-layer \texttt{PharmGNN} encoder ($l_{\max}=3$, $k_{\mathrm{NN}}=10$, $r_{\max}=6.0$~\AA{}) with four components:
\begin{enumerate}
    \item \textbf{28D physicochemical atom descriptors (chiral-tag-free):} 10 element indicators, 6 RDKit pharmacophore flags, 8 ring/hybridization/degree/formal-charge features, plus 4 continuous 2D atomic contributions: Gasteiger partial charge,\cite{gasteiger1980iterative} Wildman--Crippen $\log P$ and molar refractivity,\cite{wildman1999crippen} and RDKit atomic TPSA contributions (\texttt{\_CalcTPSAContribs}).\cite{ertl2000tpsa,landrum2024rdkit}
    \item \textbf{Training-only exterior-shell ($R_{\max}+2$ and $R_{\max}+4$~\AA{}) Gasteiger softened-Coulomb multipole proxy:} At $96$ Fibonacci directions across two spherical shells $2$ and $4$~\AA{} beyond the heavy-atom bounding radius, we compute $V(\mathbf{g}_m) = \sum_i q_i / \sqrt{d_{im}^2 + 0.25}$ from Gasteiger charges $q_i$, project onto real spherical harmonics ($l=1,2,3$), and supervise an equivariant probe with cosine alignment loss $\mathcal{L}_{\mathrm{ESP}}$ (weight $0.18$). This auxiliary probe is discarded at inference, preserving strict $\OO$ equivariance.
    \item \textbf{Gated equivariant $\SE$ translation anchor and differentiable overlap loss:} To handle the $1.74$~\AA{} mean crystallographic centroid offset between distinct scaffolds, an equivariant attention head predicts molecular anchors $\mathbf{a}_{\mathrm{qry}}, \mathbf{a}_{\mathrm{ref}} \in \R^3$ ($\mathbf{t} = \mathbf{a}_{\mathrm{ref}} - R\,\mathbf{a}_{\mathrm{qry}}$). Training combines GN-IFT ($T=5$), rotation and anchor supervision, $\mathcal{L}_{\mathrm{ESP}}$, conformational jitter/shear augmentation ($\sigma_{\mathrm{iso}} = \sigma_{\mathrm{bend}} = 0.08$~\AA{} on query; $0.05$~\AA{} on reference), and a differentiable Grant--Pickup Gaussian ComboTanimoto loss,\cite{grant1996gaussian} $0.65\,(2 - T_{\mathrm{combo}}(R, \mathbf{t}))$.
    \item \textbf{Smooth Lie-algebra $\SE$ overlap refinement:} At inference, top-$k$ neural $O_{24}$ basins (default $k=8$ single-conformer; $k=6$/conformer on flexible $K=10$, avg.\ $42.8$ vs.\ $171$ starts/pair for \texttt{ROCS-Grad-24}) warm-start GPU Adam optimization over $(\Delta\boldsymbol{\omega}, \Delta\mathbf{t}) \in \so \times \R^3$ using a smooth Rodrigues exponential map maximizing Grant--Pickup ComboTanimoto ($T_{\mathrm{shape}} + T_{\mathrm{color}} \in [0, 2]$).
\end{enumerate}

\paragraph{Benchmarks, baselines, and timing protocol.}
On QM9 (5 seeds, 3,000 train / 2,000 unseen test, 9--29 atoms, $\sigma=0.08 \approx 0.14$~\AA{}), we evaluate seven $l=1$ neural decoders: \texttt{Equiv 6D Gram--Schmidt},\cite{zhou2019continuity} \texttt{MOGN ($l=1$ ctrl)}, \texttt{UnitNorm Kabsch}, baseline \texttt{Kabsch ($l=1$)}, \texttt{Kabsch ($l=1$) + $l=1..4$ MO Aux} (trained with the same $0.25$ multi-order cosine auxiliary loss on $l=1..4$ while decoding via $l=1$ Kabsch at inference), \texttt{Wide-64ch/50ep Kabsch} (8$\times$ wider $C_1=64$ readout, 50 epochs, cosine auxiliary loss), and \texttt{Kabsch + Final CG-TP} ($l \ge 2$ mixed into $l=1$ via a final Clebsch--Gordan tensor product), alongside three equivariant backbones (TFN, Equiformer-3D, MACE), first-order RGD sweeps, and non-learned \texttt{PCA-4way + ICP}.\cite{besl1992icp} On LOBSTER~2024, we compare against a full-configuration \texttt{$\SE$-ESP-Kabsch ($l=1$)} control (identical 28D descriptors, softened-Coulomb proxy, equivariant anchor, augmentation, and ComboTanimoto loss, switching only the rotation head to closed-form Kabsch), \texttt{PCA-4way (Combo)}, CPU RDKit \texttt{Open3DALIGN} (\texttt{Crippen-O3A}, \texttt{MMFF94-O3A}),\cite{tosco2011open3dalign} and GPU \texttt{ROCS-Grad-$k$ Smooth $\SE$} across strictly nested deterministic $O_{24}$ start subsets ($k \in \{1, 2, 4, 8, 24\}$ single-conformer; $k \in \{1, 2, 4, 6, 24\}$/conf flexible). Unless noted otherwise, training and synchronized inference timings (median of seven interleaved runs after warmup) use a single NVIDIA RTX~3090 GPU; QM9 end-to-end batch-amortization scaling is additionally profiled on an NVIDIA A100 GPU. Supporting PoseBusters-424 ligand rotation recovery (including Matrix--Fisher) is provided in Supporting Information Section~S3.

% ==============================================================================
% 3. RESULTS AND DISCUSSION
% ==============================================================================
\section{Results and Discussion}
\label{sec:results}

\subsection{Mechanistic Validation on QM9: Strong $l=1$ Controls, Backbone Generality, and Remark~3 Acceleration}
\label{sec:res_qm9}

\begin{figure}[tp]
    \centering
    \includegraphics[width=\textwidth]{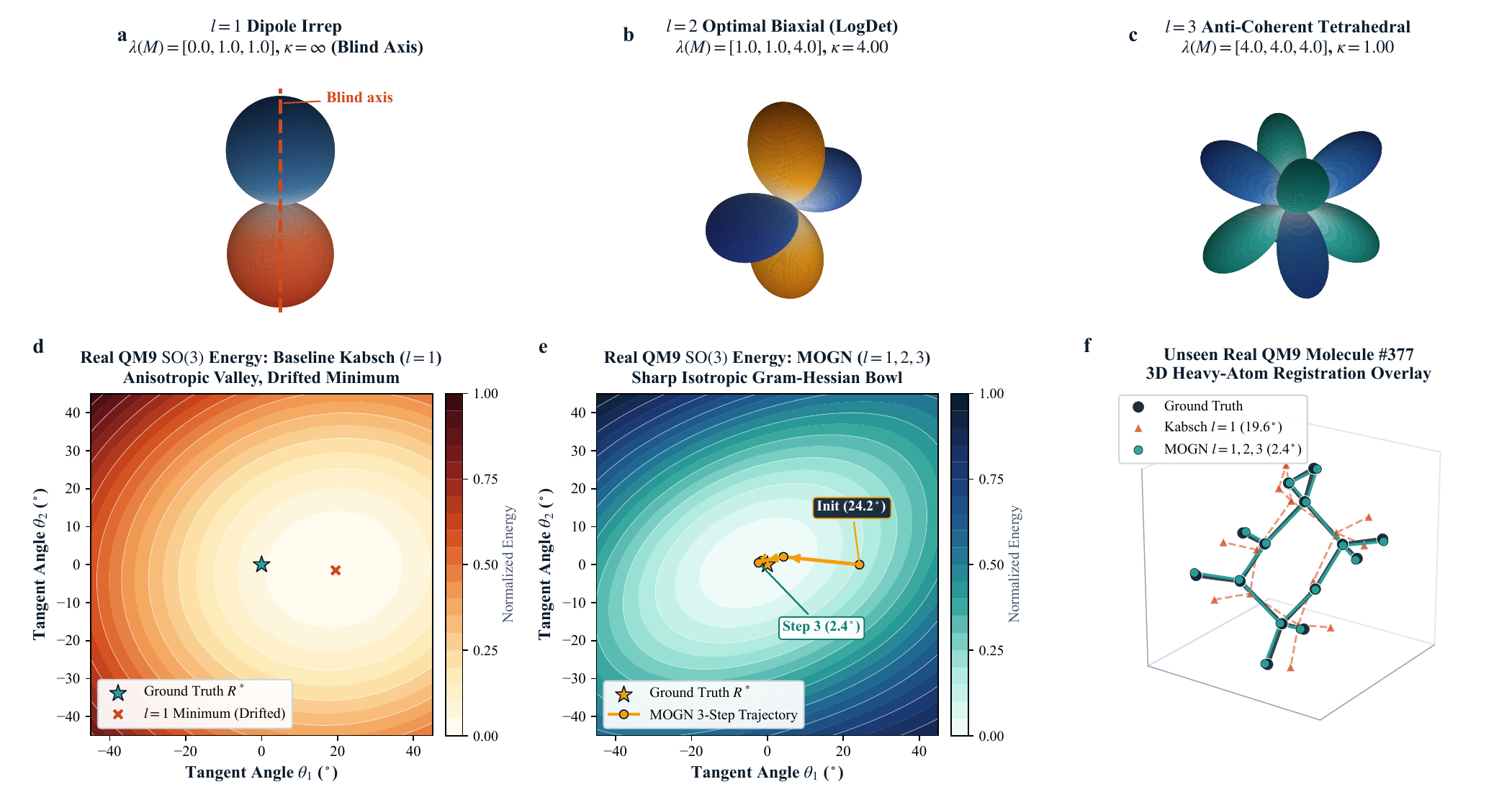}
    \caption{\textbf{Rotation Gram geometry of real $\SO$ irreps and local alignment landscape on QM9.}
    \textbf{a--c}, Single-channel real spherical-harmonic descriptors on $S^{2l}$ illustrating Theorem~\ref{thm:stratification}: \textbf{a}, $l=1$ dipole exhibits a mandatory rotational blind axis ($\lambda=(0,1,1)$, $\kappa=\infty$); \textbf{b}, optimal biaxial $l=2$ quadrupole selected by $-\log\det M$ attains the $\kappa=4$ floor ($\lambda=(1,1,4)$) despite Frobenius constancy on $S^4$; \textbf{c}, optimal $l=3$ tetrahedral anticoherent state ($Y_{3,-2} \propto xyz$) achieves strict isotropy ($\lambda=(4,4,4)$, $\kappa=1$).
    \textbf{d--f}, Unseen QM9 molecule \#377: \textbf{d}, $l=1$ alignment energy shows an anisotropic valley with a drifted minimum ($19.6^\circ$); \textbf{e}, multi-order $l=1,2,3$ MOGN forms a sharp isotropic Gram--Hessian bowl converging in three steps ($24.2^\circ \to 2.4^\circ$); \textbf{f}, corresponding 3D heavy-atom superposition.}
    \label{fig:gram_teaser}
\end{figure}

Figure~\ref{fig:gram_teaser} illustrates the single-channel rotation Gram stratification (Theorem~\ref{thm:stratification}) and its effect on an unseen QM9 molecule: $l=1$ alignment produces a broad anisotropic valley with a drifted minimum ($19.6^\circ$), whereas multi-order $l=1,2,3$ Gram preconditioning yields a steep, well-conditioned bowl converging in three Gauss--Newton steps (from $24.2^\circ$ initialization to $2.4^\circ$).

\begin{figure}[tp]
    \centering
    \includegraphics[width=\textwidth]{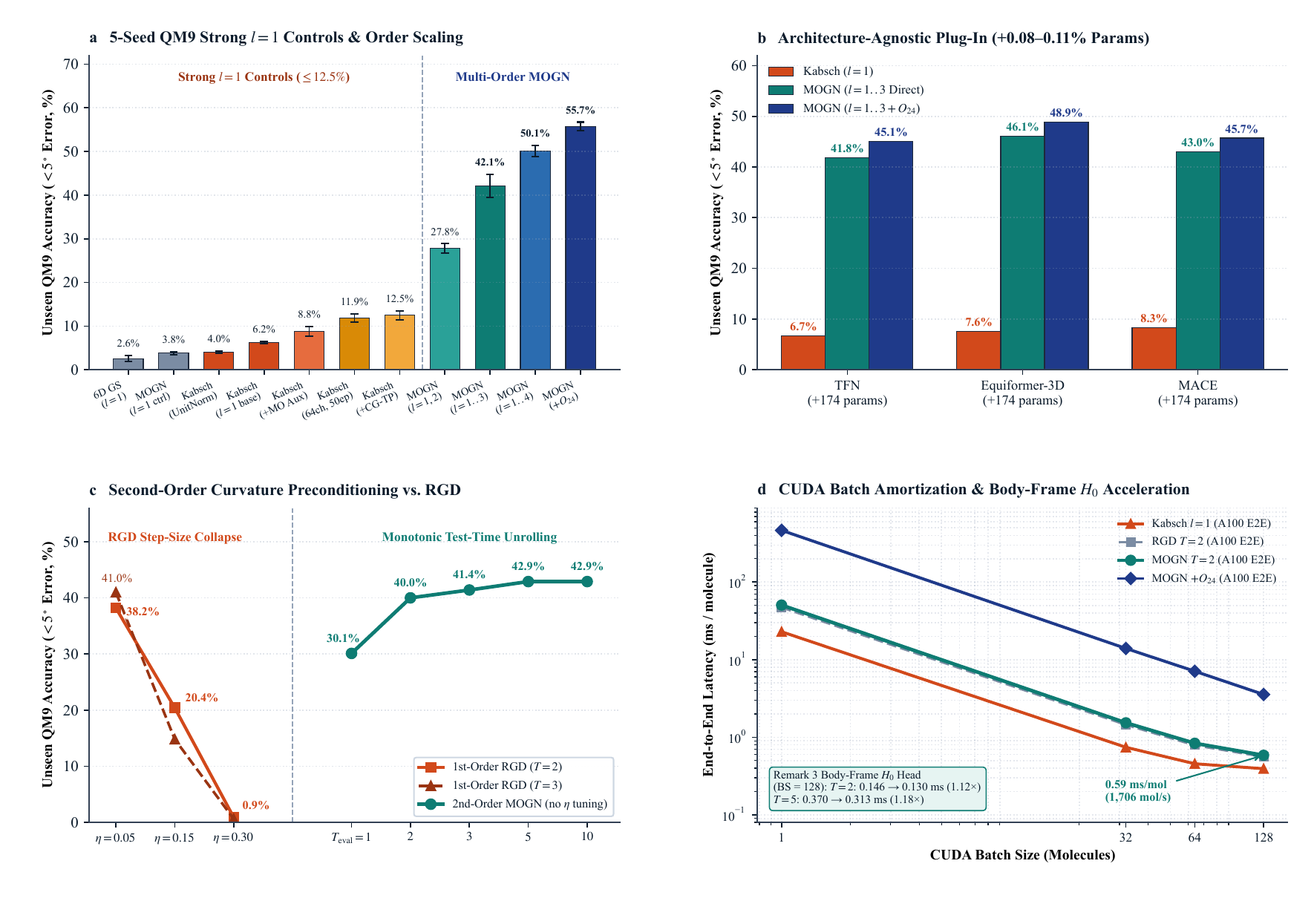}
    \caption{\textbf{Mechanistic validation on QM9: strong $l=1$ controls, backbone generality, curvature stability, and CUDA latency.}
    \textbf{a}, Five-seed QM9 accuracy ($<5^\circ$, mean $\pm$ s.d., $n=2,000$ unseen molecules): all seven globally pooled $l=1$ decoders remain $\le 12.5\%$ even with matched $l=1..4$ multi-order cosine auxiliary supervision ($8.8\%$), 8$\times$-wide 50-epoch readouts ($11.9\%$), or final Clebsch--Gordan tensor products ($12.5\%$), whereas multi-order MOGN scales monotonically to $50.1\%$ Direct and $55.7\%$ with $+O_{24}$.
    \textbf{b}, Plug-and-play transfer across three distinct equivariant backbones (TFN, Equiformer-3D, MACE; $+174$ head parameters $= +0.08\%$--$0.11\%$).
    \textbf{c}, First-order Riemannian gradient descent (RGD) collapses when its step size shifts from $\eta=0.05$ to $0.30$ ($38.2\% \to 0.9\%$), whereas curvature-preconditioned MOGN improves monotonically under test-time unrolling ($T_{\mathrm{eval}} = 1 \to 10$).
    \textbf{d}, End-to-end A100 CUDA batch amortization reaching $0.59\text{ ms}\,\text{mol}^{-1}$ ($1,706\text{ mol}\,\text{s}^{-1}$) for Direct MOGN ($3.56\text{ ms}\,\text{mol}^{-1}$ for $+O_{24}$) at $\mathrm{BS}=128$, with inset reporting Remark~\ref{rem:h0_covariance}'s constant-$H_0$ body-frame head acceleration ($1.12\times$--$1.20\times$).}
    \label{fig:qm9_mech}
\end{figure}

Table~\ref{tab:qm9_causal} and Fig.~\ref{fig:qm9_mech}a present our five-seed causal controls across decoders operating on globally pooled equivariant descriptors ($n = 2,000$ unseen QM9 molecules per seed):

\begin{table}[tp]
\centering
\caption{\textbf{Five-seed mechanistic causal controls on unseen QM9 molecules (9--29 atoms, $\sigma=0.08$, $T=2$ GN steps, $n=2,000$ unseen test molecules per seed).} All neural decoders operate on the same globally pooled 2-layer $l_{\max}=4$ equivariant backbone unless noted. Classical same-molecule \texttt{PCA-4way + ICP} is shown as a non-learned reference.}
\label{tab:qm9_causal}
\footnotesize
\setlength{\tabcolsep}{4.0pt}
\resizebox{\textwidth}{!}{%
\begin{tabular}{@{}lrrrrrr@{}}
\toprule
Method / Causal Control & Params & Mean ($^\circ$) & Med ($^\circ$) & $<5^\circ$ (\%) & $<10^\circ$ (\%) & $\kappa_{\mathrm{med}}(H)$ \\
\midrule
\multicolumn{7}{@{}l}{\textit{\textbf{Strong $l=1$ Neural Controls (25 epochs unless noted)}}} \\
\midrule
Equiv.\ 6D Gram--Schmidt ($2\times 1o$) & 103,331 & $39.04 \pm 0.48$ & $26.08 \pm 0.54$ & $2.57 \pm 0.67$ & 13.14 & --- \\
MOGN ($l=1$ ctrl, Direct / $+O_{24}$)$^a$ & 103,415 & $26.43 \pm 0.77$ & $19.40 \pm 0.35$ & $3.81 \pm 0.38$ / $3.59 \pm 0.27$ & 18.25 & 26.86 \\
Kabsch ($l=1$, Unit-Normalized) & 103,379 & $25.62 \pm 0.58$ & $18.63 \pm 0.18$ & $4.03 \pm 0.21$ & 19.73 & --- \\
Kabsch ($l=1$, Baseline) & 103,379 & $20.41 \pm 0.85$ & $14.83 \pm 0.46$ & $6.23 \pm 0.28$ & 28.11 & --- \\
Kabsch ($l=1$, +0.25 Cosine Aux on $l=1$) & 103,379 & $20.73 \pm 0.78$ & $14.83 \pm 0.64$ & $6.74 \pm 0.74$ & 27.85 & --- \\
Kabsch ($l=1$, +0.25 MO Cosine Aux on $l=1..4$)$^b$ & 103,379 & $18.21 \pm 0.64$ & $13.10 \pm 0.44$ & $8.83 \pm 1.12$ & 34.39 & --- \\
Kabsch ($l=1$, Wide 64-ch, 50 ep, +Aux) & 103,827 & $15.59 \pm 0.45$ & $11.36 \pm 0.19$ & $11.85 \pm 0.89$ & 42.42 & --- \\
Kabsch ($l=1$, +Final CG-TP $l\!\ge\!2\!\to\!1$) & 106,195 & $15.32 \pm 0.45$ & $11.21 \pm 0.19$ & $12.47 \pm 0.97$ & 43.17 & --- \\
\midrule
\multicolumn{7}{@{}l}{\textit{\textbf{Multi-Order MOGN Ablations (25 epochs, $+64$ to $+96$ head params over baseline)}}} \\
\midrule
MOGN ($l=1,2$ + Sym.\ Frobenius) & 103,443 & $12.58 \pm 0.37$ & $7.21 \pm 0.16$ & $27.75 \pm 1.19$ & 69.72 & 2.33 \\
MOGN ($l=1,2$ + $-\log\det M$) & 103,443 & $12.64 \pm 0.42$ & $7.28 \pm 0.17$ & $27.81 \pm 1.06$ & 70.00 & 2.43 \\
MOGN ($l=1,2,3$ + $-\log\det M$) & 103,463 & $10.76 \pm 0.49$ & $5.62 \pm 0.22$ & $42.09 \pm 2.67$ & 83.36 & 2.21 \\
MOGN ($l=1..4$ + $-\log\det M$, Direct) & 103,475 & $10.68 \pm 0.62$ & $5.00 \pm 0.09$ & $50.06 \pm 1.30$ & 85.31 & 2.25 \\
\textbf{MOGN ($l=1..4$ + $-\log\det M$ + $O_{24}$)} & \textbf{103,475} & $\mathbf{9.39 \pm 0.41}$ & $\mathbf{4.65 \pm 0.12}$ & $\mathbf{55.72 \pm 1.01}$ & \textbf{87.84} & \textbf{2.25} \\
\midrule
\multicolumn{7}{@{}l}{\textit{\textbf{Classical Same-Molecule Point-Cloud Reference (Non-Learned)}}} \\
\midrule
PCA-4way + Chamfer / PCA-4way + ICP & --- & 13.68 / 5.97 & 6.55 / 2.31 & 34.85 / 94.50 & 71.20 / 97.40 & --- \\
\bottomrule
\end{tabular}%
}
\vspace{2pt}
\begin{flushleft}
\scriptsize $^a$For \texttt{MOGN ($l=1$ ctrl)}, Mean / Med / $<5^\circ$ values list Direct inference; $+O_{24}$ yields Mean $30.67^\circ$, Med $20.43^\circ$, and $<5^\circ = 3.59 \pm 0.27\%$. $^b$Trains with an auxiliary $l=1..4$ linear readout ($103,539$ training params) under the exact same $0.25$ multi-order cosine loss as MOGN, then discards $l \ge 2$ at inference ($103,379$ inference params).
\end{flushleft}
\end{table}

\paragraph{Effect of unit normalization and strong $l=1$ controls.}
Projecting $l=1$ channels onto $S^2$ (\texttt{UnitNorm Kabsch}) removes magnitude weighting of noisy vectors, reducing accuracy from $6.23 \pm 0.28\%$ to $4.03 \pm 0.21\%$ (Med $14.83^\circ \to 18.63^\circ$) and accounting for most of the gap between standard \texttt{Kabsch ($l=1$)} and \texttt{MOGN ($l=1$ ctrl)} ($3.81 \pm 0.38\%$); \texttt{Equiv 6D Gram--Schmidt} drops further to $2.57 \pm 0.67\%$. Training \texttt{Kabsch ($l=1$)} on the identical $l_{\max}=4$ backbone with the same $0.25$ multi-order $l=1..4$ cosine descriptor supervision as MOGN (discarding $l \ge 2$ only at decoding) raises accuracy modestly to $8.83 \pm 1.12\%$ (Med $13.10 \pm 0.44^\circ$), confirming that multi-order training supervision alone does not overcome the $l=1$ decoding bottleneck. Expanding $l=1$ Kabsch to 64 channels and 50 epochs (\texttt{Wide-64ch/50ep Kabsch}, 103,827 parameters) reaches $11.85 \pm 0.89\%$, matching \texttt{Kabsch + Final CG-TP} ($12.47 \pm 0.97\%$). By contrast, decoding $l = 1..4$ directly via MOGN ($T=2$, 103,475 parameters, 25 epochs) reaches $50.06 \pm 1.30\%$ Direct ($5.7\times$ higher than multi-order-supervised Kabsch) and $55.72 \pm 1.01\%$ with $+O_{24}$ ($6.3\times$). On same-molecule self-registration, non-learned \texttt{PCA-4way + ICP} remains stronger ($94.5\% < 5^\circ$) because source and target share identical coordinates up to Gaussian noise; the practical advantage of learned multi-order descriptors emerges in correspondence-free cross-scaffold alignment (Section~\ref{sec:res_lobster}).

\paragraph{Theorem~\ref{thm:stratification} verification, backbone transfer, and Remark~\ref{rem:h0_covariance} acceleration.}
On a single $l=2$ channel ($C_2=1$, 5 seeds; Supporting Information, Fig.~S1a), automatic differentiation verifies Frobenius constancy on $S^4$ ($\max|\nabla| = 7.6 \times 10^{-10}$), and $-\log\det M$ halves 90th-percentile Gram conditioning ($83.3 \to 44.4$, $p = 8.2 \times 10^{-5}$) while lowering ill-conditioned instances ($\kappa > 20$) from $35.5\%$ to $21.7\%$. In multi-channel $l=1,2$ networks ($C_2 = 8$), cross-channel superposition breaks aggregate constancy, yielding equivalent accuracy for symmetric Frobenius ($27.75 \pm 1.19\%$) and $-\log\det$ ($27.81 \pm 1.06\%$, $p = 0.945$). Across architectures (Fig.~\ref{fig:qm9_mech}b), plugging MOGN ($+174$ parameters) onto TFN, Equiformer-3D, and MACE lifts $<5^\circ$ accuracy by $+37$--$41\text{ pp}$ with $+O_{24}$ ($6.7\% \to 45.1\%$, $7.6\% \to 48.9\%$, and $8.3\% \to 45.7\%$). Whereas first-order RGD degrades sharply as $\eta$ increases from $0.05$ to $0.30$ ($38.2\% \to 0.9\%$; Fig.~\ref{fig:qm9_mech}c), second-order MOGN improves monotonically under test-time unrolling ($T_{\mathrm{eval}} = 1 \to 10$: $30.1\% \to 42.9\%$), amortizes to $0.59\text{ ms}\,\text{mol}^{-1}$ Direct ($3.56\text{ ms}\,\text{mol}^{-1}$ $+O_{24}$) at $\mathrm{BS}=128$ (Fig.~\ref{fig:qm9_mech}d; Supporting Information, Table~S2), and gains a further $1.12\times$--$1.20\times$ head speedup via Remark~\ref{rem:h0_covariance}'s body-frame $H_0$ update ($T=5$: $0.370 \to 0.313\text{ ms}\,\text{mol}^{-1}$). Consistent gains hold on PoseBusters-424 ligand rotation recovery ($98.0 \pm 0.1\%$ $<1$~\AA{} vs.\ $73.0\%$ Kabsch, $68.7\%$ Matrix--Fisher, and $95.9\%$ \texttt{PCA-4way + ICP}; Supporting Information, Table~S3).

\subsection{Zero-Correspondence Cross-Scaffold 3D Ligand Overlay and Chiral PDB Ligand $\OO$ Parity}
\label{sec:res_lobster}

\begin{figure}[tp]
    \centering
    \includegraphics[width=\textwidth]{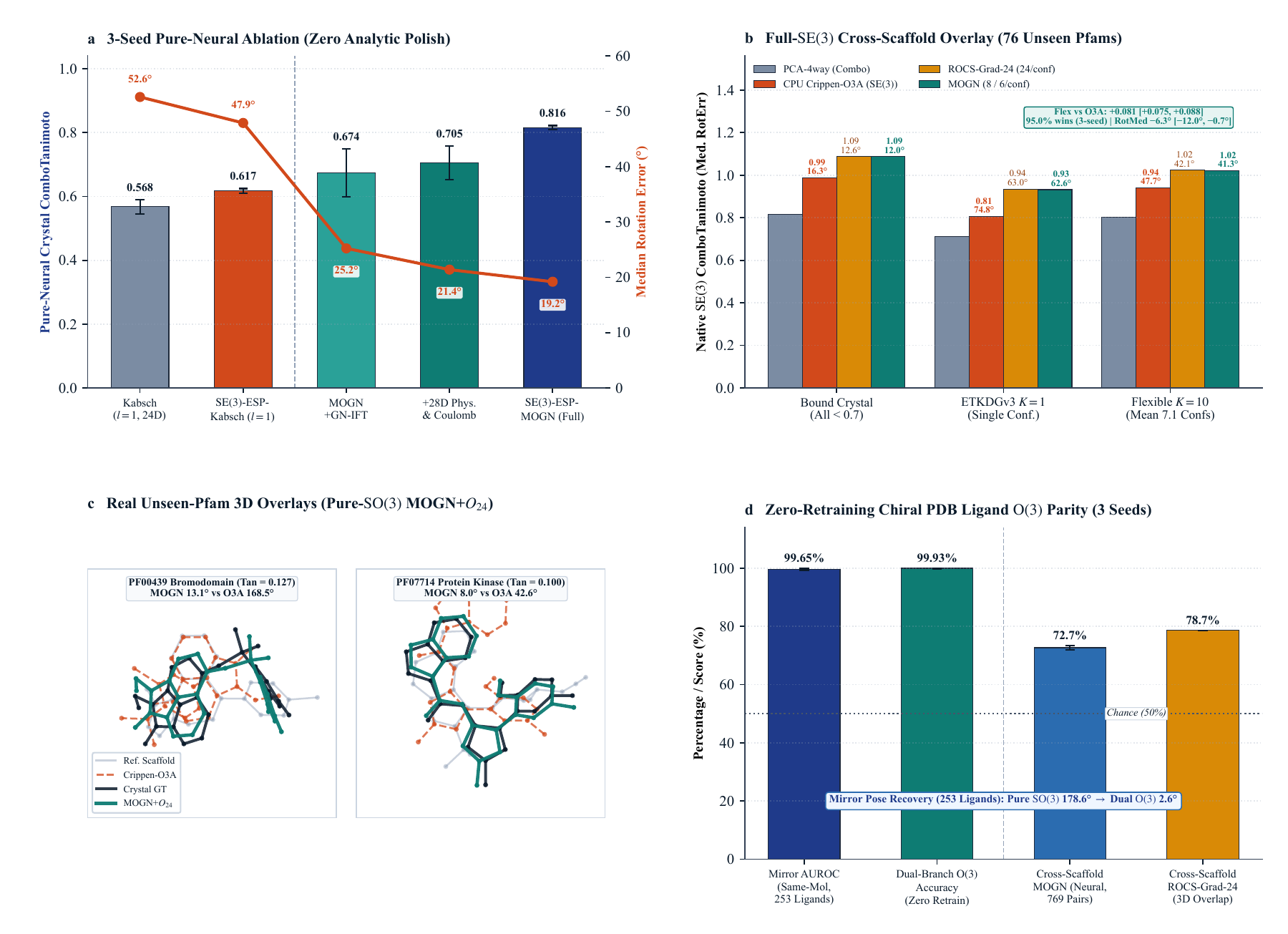}
    \caption{\textbf{Unseen-Pfam cross-scaffold 3D ligand overlay and zero-retraining $\OO$ chirality on LOBSTER~2024 (3 seeds, $n=2,000$ pairs, 76 unseen Pfams).}
    \textbf{a}, Three-seed pure-neural $\SE$ ablation (zero analytic overlap polish): even equipped with the identical full 28D + softened-Coulomb + anchor + ComboTanimoto pipeline, \texttt{$\SE$-ESP-Kabsch ($l=1$)} reaches only $0.617 \pm 0.007$ ($47.9^\circ$ RotMed), whereas switching solely to multi-order MOGN ($+612$ head parameters) reaches $0.816 \pm 0.006$ ($19.2^\circ$).
    \textbf{b}, Full-$\SE$ comparison across Bound Crystal, single-conformer ETKDGv3 ($K=1$), and flexible multi-conformer ETKDGv3 ($K=10$): neural-initialized \texttt{$\SE$-ESP-MOGN} outperforms native-$\SE$ CPU Crippen-O3A on $95.0\%$ of flexible pairs (paired 132-ensemble bootstrap $\Delta\mathrm{Combo} = +0.081$ [$+0.075, +0.088$], $\Delta\mathrm{RotMed} = -6.3^\circ$ [$-12.0^\circ, -0.7^\circ$]) and yields the lowest crystallographic orientation error across all three regimes.
    \textbf{c}, Real unseen-Pfam 3D cross-scaffold overlays (pure-$\SO$ MOGN+$O_{24}$ vs.\ Crippen-O3A on \texttt{PF00439} bromodomain and \texttt{PF07714} kinase).
    \textbf{d}, Zero-retraining $\OO$ parity across 253 chiral PDB ligands from LOBSTER (same-molecule mirror test: $\mathrm{AUROC}=0.9965$, $99.93\%$ accuracy, pose recovery $178.6^\circ \to 2.6^\circ$) and 769 chiral cross-scaffold pairs (pure-neural MOGN $72.7\%$ vs.\ classical 3D \texttt{ROCS-Grad-24} $78.7\%$ co-crystallized enantiomer preference).}
    \label{fig:lobster_se3}
\end{figure}

We next evaluate MOGN on genuine correspondence-free scaffold hopping across 76 unseen Pfam protein families on LOBSTER~2024 ($n = 2,000$ unseen pairs from 132 ensembles, 3 seeds; Table~\ref{tab:lobster_se3} and Fig.~\ref{fig:lobster_se3}; full stratified tables with cluster-bootstrap CIs in Supporting Information, Table~S4).

\begin{table}[tp]
\centering
\caption{\textbf{Three-seed cross-scaffold 3D ligand overlay on unseen-Pfam LOBSTER~2024 (76 unseen Pfam families, 132 ensembles, $n=2,000$ pairs).} ComboTanimoto ($T_{\mathrm{shape}}+T_{\mathrm{color}} \in [0, 2]$) and median crystallographic rotation error (RotMed) are reported for bound crystal queries (raw-pocket Crystal-Pose Reference $0.905$; centered $0.749$), single-conformer ETKDGv3 ($K=1$), and flexible multi-conformer ETKDGv3 ($K=10$, mean $7.14$ conformers). Latencies are measured on a single GPU unless marked CPU.}
\label{tab:lobster_se3}
\footnotesize
\setlength{\tabcolsep}{3.4pt}
\resizebox{\textwidth}{!}{%
\begin{tabular}{@{}lrrrrrrrrrr@{}}
\toprule
& \multicolumn{3}{c}{\textbf{Bound Crystal ($n=2,000$)}} & \multicolumn{2}{c}{\textbf{ETKDGv3 $K=1$}} & \multicolumn{3}{c}{\textbf{Flexible ETKDGv3 $K=10$}} & \multicolumn{2}{c}{\textbf{Latency (ms\,pair$^{-1}$)}} \\
\cmidrule(lr){2-4} \cmidrule(lr){5-6} \cmidrule(lr){7-9} \cmidrule(lr){10-11}
Method & All $<0.7$ & Hard $<0.3$ & RotMed & All $<0.7$ & RotMed & All $<0.7$ & Hard $<0.3$ & RotMed & Cryst./$K1$ & Flex $K10$ \\
\midrule
\multicolumn{11}{@{}l}{\textit{\textbf{Pure-Neural Decoders (Zero Analytic Overlap Polish; 3 Seeds; $\sim$203k--205k Parameters)}}} \\
\midrule
PharmGNN + Kabsch ($l=1$, 24D) & $0.568 \pm 0.022$ & 0.436 & $52.6^\circ$ & $0.456 \pm 0.019$ & $83.1^\circ$ & --- & --- & --- & 0.94$^\dagger$ & --- \\
PharmGNN + MOGN ($l=1$ ctrl, $+O_{24}$) & $0.532 \pm 0.020$ & 0.417 & $59.0^\circ$ & $0.436 \pm 0.021$ & $85.8^\circ$ & --- & --- & --- & --- & --- \\
$\SE$-ESP-Kabsch ($l=1$, Full 28D+ESP+CT)$^a$ & $0.617 \pm 0.007$ & 0.477 & $47.9^\circ$ & $0.503 \pm 0.009$ & $76.7^\circ$ & $0.633 \pm 0.006$ & 0.541 & $61.1^\circ$ & 0.94 & --- \\
MOGN ($l=1..3$) + GN-IFT ($T=5$, 24D) & $0.674 \pm 0.075$ & 0.533 & $25.2^\circ$ & $0.530 \pm 0.059$ & $95.0^\circ$ & --- & --- & --- & 7.96 & --- \\
\quad + 28D Phys.\ \& Exterior-Shell Coulomb Proxy & $0.705 \pm 0.053$ & 0.565 & $21.4^\circ$ & $0.552 \pm 0.043$ & $90.6^\circ$ & --- & --- & --- & 7.96 & --- \\
\textbf{$\SE$-ESP-Implicit-MOGN (Full, $+612$ head)} & $\mathbf{0.816 \pm 0.006}$ & \textbf{0.667} & $\mathbf{19.2^\circ}$ & $\mathbf{0.655 \pm 0.009}$ & $81.1^\circ$ & $\mathbf{0.786 \pm 0.008}$ & \textbf{0.692} & $\mathbf{49.7^\circ}$ & 7.96 & --- \\
\midrule
\multicolumn{11}{@{}l}{\textit{\textbf{Full-$\SE$ Classical Baselines vs.\ Neural-Initialized Smooth $\SE$ Refinement}}} \\
\midrule
PCA-4way (Combo Rescore, $SO(3)$) & 0.816 & 0.706 & $48.1^\circ$ & 0.712 & $97.5^\circ$ & 0.802 & 0.729 & $80.2^\circ$ & 0.70 (1T CPU) & 2.69 \\
CPU Crippen-O3A (Native $\SE$, RDKit) & 0.988 & 0.809 & $16.3^\circ$ & 0.806 & $74.8^\circ$ & 0.941 & 0.828 & $47.7^\circ$ & 10.65 (1T CPU) & 132.7 (1T) / 9.66 (16T) \\
CPU MMFF94-O3A (Native $\SE$, RDKit) & 1.001 & 0.824 & $13.8^\circ$ & 0.814 & $72.2^\circ$ & --- & --- & --- & 20.85 (1T CPU) & --- \\
GPU ROCS-Grad-$k$ (Matched: 8 / 6/conf) & 1.078 & 0.923 & $13.8^\circ$ & 0.925 & $68.4^\circ$ & 1.013 & 0.913 & $44.9^\circ$ & 2.27 & 13.7$^c$ \\
$\SE$-ESP-Kabsch ($l=1$) + Smooth $\SE$ (8 / 6/conf) & $1.084 \pm 0.001$ & 0.930 & $12.9^\circ$ & $0.929 \pm 0.000$ & $63.3^\circ$ & $1.017 \pm 0.001$ & 0.915 & $42.3^\circ$ & --- & --- \\
GPU ROCS-Grad-24 Smooth $\SE$ (24/conf, avg.\ 171) & \textbf{1.088} & \textbf{0.935} & $12.6^\circ$ & \textbf{0.935} & $63.0^\circ$ & \textbf{1.023} & \textbf{0.923} & $42.1^\circ$ & \textbf{2.27} & \textbf{13.7}$^c$ \\
\textbf{$\SE$-ESP-MOGN + Smooth $\SE$ (8 / Top-6/conf)}$^b$ & $\mathbf{1.087 \pm 0.000}$ & $\mathbf{0.933}$ & $\mathbf{12.0^\circ}$ & $\mathbf{0.932 \pm 0.001}$ & $\mathbf{62.6^\circ}$ & $\mathbf{1.022 \pm 0.001}$ & $\mathbf{0.921}$ & $\mathbf{41.3^\circ}$ & 10.19$^c$ & 162.1$^c$ \\
\bottomrule
\end{tabular}%
}
\vspace{2pt}
\begin{flushleft}
\scriptsize $^a$Full-configuration control ($204,145$ params vs.\ $204,757$ for \texttt{$\SE$-ESP-MOGN}): identical 28D descriptors, exterior-shell softened-Coulomb proxy, equivariant $\SE$ anchor, augmentation, and ComboTanimoto loss, replacing only the rotation head with closed-form Kabsch ($l=1$). $^b$Uses top-8 starts on Crystal/$K=1$ ($3\times$ fewer than \texttt{ROCS-Grad-24}) and top-6 starts/conformer on Flexible $K=10$ ($4\times$ fewer/conformer); outperforms CPU Crippen-O3A on $95.0\%$ of the $2,000$ unseen-Pfam pairs (132-ensemble bootstrap $\Delta\mathrm{Combo}=+0.0814$ [$+0.0749, +0.0877$], $\Delta\mathrm{RotMed}=-6.29^\circ$ [$-11.98^\circ, -0.74^\circ$]). $^c$Synchronized GPU timings (3-stage breakdown and host-paging timings in Supporting Information, Table~S4): \texttt{MOGN} takes $0.89$ GNN + $7.08$ $O_{24}$ + $2.23$ $\SE = 10.19\text{ ms}$ on Crystal ($6.75 + 121.59 + 33.79 = 162.13\text{ ms}$ on $K=10$). $^\dagger$Direct single-pass neural inference ($\mathrm{BS}=128$) takes $0.94 / 1.07\text{ ms}\,\text{pair}^{-1}$ for Kabsch / Direct MOGN.
\end{flushleft}
\end{table}

Three findings emerge from Table~\ref{tab:lobster_se3} and Fig.~\ref{fig:lobster_se3}:

\paragraph{1. Isolating multi-order decoding from full $\SE$ system synergy.}
Without analytic overlap polish, baseline \texttt{PharmGNN + Kabsch ($l=1$, 24D)} reaches Crystal ComboTanimoto $0.568 \pm 0.022$ ($52.6^\circ$ RotMed), and \texttt{MOGN ($l=1$ ctrl)} reaches $0.532$ ($59.0^\circ$). Equipping closed-form Kabsch ($l=1$) with the full 28D descriptors, softened-Coulomb proxy, equivariant $\SE$ anchor, conformational augmentation, and differentiable ComboTanimoto loss (\texttt{$\SE$-ESP-Kabsch ($l=1$)}, 204,145 parameters) raises pure-neural Crystal ComboTanimoto only to $0.617 \pm 0.007$ ($47.9 \pm 1.3^\circ$ RotMed; $0.503 \pm 0.009$ on $K=1$; $0.633 \pm 0.006$ on Flexible $K=10$). Switching \emph{solely} the rotation head to multi-order MOGN ($+612$ parameters) yields a pure-neural gain of $\mathbf{+0.199}$ ComboTanimoto ($0.617 \to \mathbf{0.816 \pm 0.006}$) and a $2.5\times$ reduction in crystallographic rotation error ($47.9^\circ \to \mathbf{19.2 \pm 0.1^\circ}$; $K=10$: $0.633 \to \mathbf{0.786 \pm 0.008}$). Intermediate ablations decompose the remaining system synergy (Fig.~\ref{fig:lobster_se3}a): multi-order GN-IFT alone lowers RotMed to $25.2 \pm 2.8^\circ$ ($0.674 \pm 0.075$), adding 28D physicochemical and softened-Coulomb supervision lowers RotMed to $21.4 \pm 0.4^\circ$ ($0.705 \pm 0.053$), and adding differentiable ComboTanimoto loss stabilizes pure-neural overlap while reducing seed s.d.\ by $9\times$ ($0.816 \pm 0.006$). Figure~\ref{fig:lobster_se3}c illustrates two unseen-Pfam pure-$\SO$ scaffold hops (\texttt{PF00439} bromodomain, 2D Tanimoto $0.127$; \texttt{PF07714} kinase, 2D Tanimoto $0.100$) where Crippen-O3A flips by $168.5^\circ$ and $42.6^\circ$ while MOGN+$O_{24}$ recovers the co-crystallized orientation within $13.1^\circ$ and $8.0^\circ$.

\paragraph{2. Full-$\SE$ flexible overlay, start-budget scaling, and runtime breakdown.}
Warm-starting smooth Lie-algebra $\SE$ refinement from the neural basins outperforms both native-$\SE$ CPU Open3DALIGN and \texttt{$\SE$-ESP-Kabsch ($l=1$) + Smooth $\SE$} across all three regimes (Table~\ref{tab:lobster_se3} and Fig.~\ref{fig:lobster_se3}b). On Flexible $K=10$, paired 132-ensemble bootstrap 95\% confidence intervals against CPU Crippen-O3A exclude zero for both overlap and orientation: $\Delta\mathrm{Combo} = \mathbf{+0.0814}$ ($[+0.0749, +0.0877]$), $\Delta\mathrm{RotMed} = \mathbf{-6.29^\circ}$ ($[-11.98^\circ, -0.74^\circ]$), and pair win rate $\mathbf{95.0\%}$ (Pfam-level CIs are nearly identical; Supporting Information, Table~S4).

\begin{figure}[tp]
    \centering
    \includegraphics[width=\textwidth]{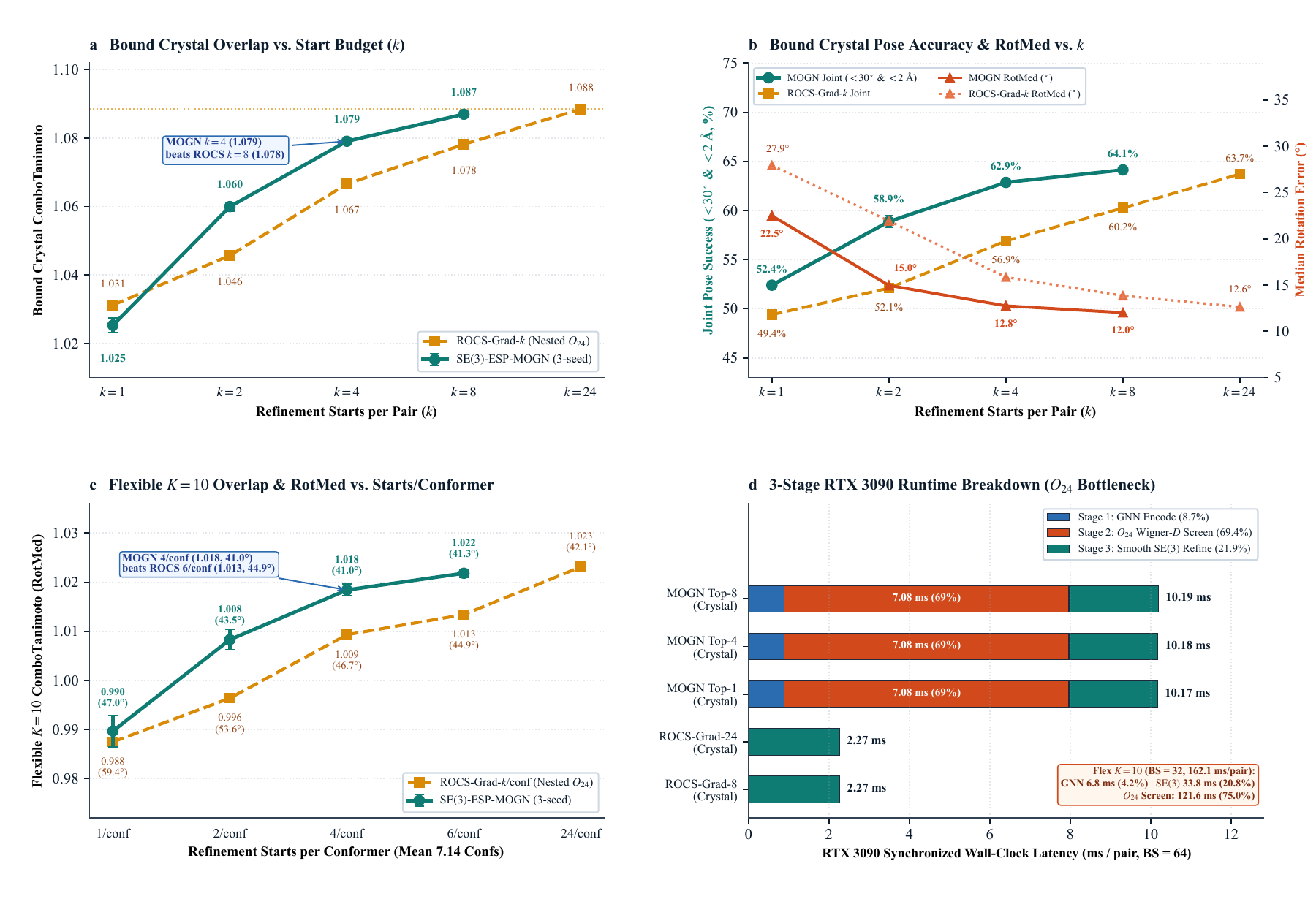}
    \caption{\textbf{Matched start-budget scaling curves and 3-stage GPU runtime breakdown on unseen-Pfam LOBSTER~2024 ($n=2,000$ pairs).}
    \textbf{a,b}, Bound Crystal ComboTanimoto (\textbf{a}) and joint pose success ($<30^\circ\ \&\ <2$~\AA{}) / median rotation error (\textbf{b}) across identical start budgets $k \in \{1, 2, 4, 8, 24\}$ comparing 3-seed \texttt{$\SE$-ESP-MOGN} against nested uniform-$O_{24}$ \texttt{ROCS-Grad-$k$}: 4-start MOGN exceeds 8-start \texttt{ROCS-Grad-8}, and 8-start MOGN matches 24-start \texttt{ROCS-Grad-24} with lower RotMed ($12.0^\circ$ vs.\ $12.6^\circ$) and higher joint success ($64.1\%$ vs.\ $63.7\%$).
    \textbf{c}, Flexible multi-conformer ETKDGv3 ($K=10$): 4-start/conformer MOGN surpasses 6-start/conformer \texttt{ROCS-Grad-6} ($1.018$ / $41.0^\circ$ vs.\ $1.013$ / $44.9^\circ$) and matches 24-start/conformer joint accuracy ($43.0\%$) with $6\times$ fewer starts.
    \textbf{d}, Synchronized GPU latency breakdown ($\mathrm{BS}=64$ Crystal; inset $\mathrm{BS}=32$ Flex $K=10$): $O_{24}$ Wigner-$D$ screening accounts for $69.4\%$ ($7.08\text{ ms}$) on Crystal and $75.0\%$ ($121.6\text{ ms}$) on Flex $K=10$, whereas GNN encoding takes $0.89\text{ ms}$ ($8.7\%$).}
    \label{fig:start_budget}
\end{figure}

Figure~\ref{fig:start_budget} compares \texttt{$\SE$-ESP-MOGN} against nested uniform-$O_{24}$ \texttt{ROCS-Grad-$k$} at matched start budgets ($k \in \{1, 2, 4, 8, 24\}$ single-conformer; $k \in \{1, 2, 4, 6, 24\}$/conf flexible). Across low start counts, learned multi-order initialization delivers clear pose gains: on Bound Crystal, 4-start MOGN ($1.079$, RotMed $12.8^\circ$, joint $<30^\circ\ \&\ <2$~\AA{} $62.9\%$) exceeds 8-start \texttt{ROCS-Grad-8} ($1.078$, $13.8^\circ$, $60.2\%$), and 8-start MOGN ($1.087$, $12.0^\circ$, centroid error $0.683$~\AA{}, joint $64.1\%$) matches 24-start \texttt{ROCS-Grad-24} (132-ensemble $\Delta\mathrm{Combo} = -0.0016$ [$-0.0034, +0.0003$]) with lower orientation error and higher joint pose accuracy ($12.0^\circ$ vs.\ $12.6^\circ$; $64.1\%$ vs.\ $63.7\%$; Fig.~\ref{fig:start_budget}a,b). On Flexible $K=10$ (Fig.~\ref{fig:start_budget}c), 4-start/conformer MOGN ($1.018$, $41.0^\circ$, joint $43.0\%$) surpasses 6-start/conformer \texttt{ROCS-Grad-6} ($1.013$, $44.9^\circ$, $41.8\%$), and 6-start/conformer MOGN ($1.022$, $41.3^\circ$, $0.905$~\AA{}, joint $43.1\%$) matches 24-start/conformer \texttt{ROCS-Grad-24} ($1.023$, $42.1^\circ$, $0.912$~\AA{}, $43.0\%$) using $4\times$ fewer starts/conformer.

Synchronized GPU profiling (Fig.~\ref{fig:start_budget}d) clarifies the throughput trade-off: up to $k=24$, \texttt{ROCS-Grad-$k$} parallelizes all starts within GPU kernel-launch overhead ($2.25$--$2.27\text{ ms}\,\text{pair}^{-1}$ Crystal; $13.7\text{ ms}$ GPU-resident on $K=10$; 16-thread CPU Crippen-O3A takes $9.66\text{ ms}$). For \texttt{MOGN} (Crystal: $10.17$--$10.19\text{ ms}$; Flex $K=10$: $161.6$--$162.1\text{ ms}$), 3-stage profiling shows that GNN encoding takes only $0.89\text{ ms}$ ($8.7\%$) and Smooth $\SE$ polish $2.23\text{ ms}$ ($21.9\%$), whereas the unoptimized $O_{24}$ Wigner-$D$ screening loop accounts for $\mathbf{69.4\%}$ ($7.08\text{ ms}$) on Crystal and $\mathbf{75.0\%}$ ($121.6\text{ ms}$) on $K=10$. Precomputing or fusing Wigner-$D$ evaluations offers a direct way to reduce this runtime overhead without sacrificing differentiability or per-start sample efficiency.

\paragraph{3. Zero-retraining $\OO$ parity on chiral PDB ligands.}
Evaluating the trained chiral-tag-free \texttt{$\SE$-ESP-MOGN} checkpoint without retraining on 253 chiral PDB ligands from LOBSTER (Fig.~\ref{fig:lobster_se3}d) covers two regimes: (i) on same-molecule mirror inversion, proper vs.\ reflected alignment energy separates mirror enantiomers at $\mathrm{AUROC} = \mathbf{0.9965 \pm 0.0032}$, achieves $\mathbf{99.93 \pm 0.12\%}$ dual-branch $\OO$ accuracy, and recovers mirrored poses from $178.6^\circ$ to $\mathbf{2.6^\circ}$; (ii) across 769 unseen chiral cross-scaffold pairs (82 ensembles / 51 Pfams), pure-neural MOGN prefers the co-crystallized enantiomer on $\mathbf{72.7 \pm 0.7\%}$ of pairs (82-ensemble CI $[65.4\%, 77.2\%]$), recovering $>92\%$ of the discrimination achieved by explicit 24-start 3D Gaussian overlap (\texttt{ROCS-Grad-24}: $\mathbf{78.7\%}$, CI $[72.0\%, 84.8\%]$) without evaluating an explicit 3D pharmacophore grid.

\FloatBarrier
% ==============================================================================
% 4. CONCLUSIONS
% ==============================================================================
\section{Conclusions}
\label{sec:conclusions}

We analyzed the rigid-pose output interface of globally pooled $\SO$-equivariant molecular networks through the second-order rotation Gram matrix $M(v^{(l)})$ of real irreducible representations. Our theoretical results establish the single-channel algebraic stratification across $l=1$ (mandatory blind axis), $l=2$ (Frobenius constancy on $S^4$ motivating $-\log\det M$ regularization), and $l=3,4$ (existence of exact isotropic anticoherent states), prove the $\SO$ covariance $H(R) = R H_0 R^\top$ explaining raw geometric conditioning pose invariance and yielding a constant-$H_0$ body-frame Gauss--Newton solver, and formulate $O(1)$-memory GN-IFT training. Across 5-seed QM9 strong $l=1$ controls, 3-seed unseen-Pfam LOBSTER~2024 flexible cross-scaffold ligand overlay, and zero-retraining $\OO$ parity on 253 chiral PDB ligands, MOGN consistently outperforms parameter-matched and capacity-expanded $l=1$ decoders while transparently characterizing start-budget scaling and runtime trade-offs against classical optimizers (\texttt{PCA+ICP}, \texttt{ROCS-Grad-$k$}).

% ==============================================================================
% 5. DATA AND SOFTWARE AVAILABILITY & AUTHOR INFORMATION
% ==============================================================================
\section*{Data and Software Availability}
{\tolerance=1500\emergencystretch=2em
All benchmark datasets are publicly accessible: QM9,\cite{ramakrishnan2014qm9} LOBSTER~2024 (Zenodo DOI: \texttt{10.5281/\allowbreak zenodo.12658320}),\cite{honig2024lobsterdata} and PoseBusters.\cite{buttenschoen2024posebusters} Complete source code (including the standalone \texttt{mogn\_head.py} module with Remark~\ref{rem:h0_covariance} body-frame constant-$H_0$ refinement, GN-IFT, and smooth Lie-algebra $\SE$ optimization, a minimal working demo \texttt{mwe\_mogn\_demo.py}, zero-leakage dataset split archives, training/\allowbreak evaluation scripts, environment specifications, and exported 3D showcase structures) is publicly available under the MIT license at \url{https://github.com/cominder/MOGN} with accompanying data and reproduction scripts.\par}

\section*{Associated Content}
\textbf{Supporting Information.} Mathematical proofs of Lemma~\ref{lem:gram}, Proposition~\ref{prop:schur}, Theorems~\ref{thm:hessian}--\ref{thm:stratification}, Remark~\ref{rem:h0_covariance}, and GN-IFT (Section~S1); complete architecture, 28D feature, and hyperparameter summary (Table~S1); QM9 RGD stability, CUDA latency, and Remark~\ref{rem:h0_covariance} speedup (Table~S2); PoseBusters-424 ligand rotation recovery with Matrix--Fisher (Table~S3); full stratified LOBSTER~2024 $\SE$, cluster-bootstrap CIs, matched-budget start-count sweep, 3-stage timings, and $\OO$ chirality tables (Table~S4); forward $\SO$/$\OO$ equivariance, 28D mirror-identity, and terminal GN-IFT gradient norm verification (Table~S5); and Figure~S1 are included below as Supporting Information (Sections~S1--S4).

\section*{Author Information}
\textbf{Corresponding Author}\\
\textbf{Ning Li} --- School of Automation and Intelligent Sensing, Shanghai Jiao Tong University, Shanghai, China; E-mail: \texttt{ning\_li@sjtu.edu.cn}\\[4pt]
\textbf{Author}\\
\textbf{Simin Huo} --- School of Automation and Intelligent Sensing, Shanghai Jiao Tong University, Shanghai, China\\[4pt]
\textbf{Author Contributions:} S.H.\ conceived the mathematical framework, implemented the algorithms, executed all computational experiments, and drafted the manuscript. N.L.\ supervised the project, guided theoretical and experimental design, and revised the manuscript. Both authors approved the final version.\\[4pt]
\textbf{Notes:} The authors declare no competing financial interest.\\[4pt]
\textbf{Acknowledgments:} Computational experiments were performed on institutional GPU resources at the School of Automation and Intelligent Sensing, Shanghai Jiao Tong University.

\bibliographystyle{unsrtnat}
\bibliography{references}

% ==============================================================================
% SUPPORTING INFORMATION (MERGED FOR SINGLE-FILE ARXIV COMPILATION)
% ==============================================================================
\clearpage
\FloatBarrier
\appendix
\setcounter{section}{0}
\setcounter{subsection}{0}
\setcounter{equation}{0}
\setcounter{table}{0}
\setcounter{figure}{0}
\renewcommand{\thesection}{S\arabic{section}}
\renewcommand{\thesubsection}{S\arabic{section}.\arabic{subsection}}
\renewcommand{\theequation}{S\arabic{equation}}
\renewcommand{\thetable}{S\arabic{table}}
\renewcommand{\thefigure}{S\arabic{figure}}
\renewcommand{\theHsection}{S\arabic{section}}
\renewcommand{\theHsubsection}{S\arabic{section}.\arabic{subsection}}
\renewcommand{\theHequation}{S\arabic{equation}}
\renewcommand{\theHtable}{S\arabic{table}}
\renewcommand{\theHfigure}{S\arabic{figure}}

\begin{center}
    {\Large\textbf{Supporting Information}}\\[6pt]
    {\large Multi-Order $\SO$ Rotation Gram Geometry and Differentiable Riemannian Gauss--Newton Decoding for 3D Molecular Alignment and Ligand Overlay}\\[6pt]
    {\normalsize Simin Huo and Ning Li$^{*}$}
\end{center}
\vspace{4pt}

\section*{Contents}
\begin{itemize}\setlength{\itemsep}{1pt}
    \item \textbf{Section S1:} Mathematical Proofs (Lemma~1, Proposition~1, Theorem~1, Remark~3, GN-IFT, and Theorem~2)
    \item \textbf{Section S2:} Architecture, 28D Feature Inventory, and Hyperparameter Summary (Table~S1)
    \item \textbf{Section S3:} Complete Quantitative Tables (Tables~S2--S5)
    \item \textbf{Section S4:} Supporting Figure (Figure~S1)
\end{itemize}
\hrule
\vspace{8pt}

% ==============================================================================
% SECTION S1: MATHEMATICAL PROOFS
% ==============================================================================
\section{Mathematical Proofs}
\label{sec:si_proofs}

\subsection{Proof of Lemma~1 and Proposition~1}
\label{sec:si_lem_prop}

\paragraph{Proof of Lemma~1.}
By real orthogonality of $D^{(l)}(R) \in \mathrm{SO}(2l+1)$, differentiating the identity $D^{(l)}(R(t))^\top D^{(l)}(R(t)) = I_{2l+1}$ along $R(t) = \exp(t E_a)$ at $t=0$ yields skew-symmetry, $L_a^{(l)} = -(L_a^{(l)})^\top$. For any real $v \in \R^{2l+1}$,
\begin{equation}
    v^\top L_a^{(l)} v = (v^\top L_a^{(l)} v)^\top = v^\top (L_a^{(l)})^\top v = -v^\top L_a^{(l)} v \implies v^\top L_a^{(l)} v = 0.
    \label{eq:si_vanish}
\end{equation}
By the quadratic Casimir identity $\sum_{a=1}^3 (L_a^{(l)})^\top L_a^{(l)} = l(l+1) I_{2l+1}$, the trace of $M_{ab}(v) = (L_a^{(l)} v)^\top (L_b^{(l)} v)$ is
\begin{equation}
    \Tr(M(v)) = \sum_{a=1}^3 v^\top (L_a^{(l)})^\top L_a^{(l)} v = l(l+1)\|v\|_2^2.
    \label{eq:si_casimir}
\end{equation}
Using the adjoint identity $D^{(l)}(R)^\top L_a^{(l)} D^{(l)}(R) = \sum_{c=1}^3 R_{ac} L_c^{(l)}$ proves $\SO$ covariance:
\begin{align}
    M_{ab}(D^{(l)}(R) v)
    &= (L_a^{(l)} D^{(l)}(R) v)^\top (L_b^{(l)} D^{(l)}(R) v)
     = v^\top (D^{(l)}(R)^\top L_a^{(l)} D^{(l)}(R))^\top (D^{(l)}(R)^\top L_b^{(l)} D^{(l)}(R)) v \nonumber\\
    &= \sum_{c,d=1}^3 R_{ac} R_{bd} (L_c^{(l)} v)^\top (L_d^{(l)} v) = \left(R\,M(v)\,R^\top\right)_{ab}.
    \label{eq:si_cov}
\end{align}

\paragraph{Proof of Proposition~1.}
By Schur's lemma, real irreducible representations $D^{(l)}$ and $D^{(l')}$ for $l \neq l'$ are non-isomorphic, so $\operatorname{Hom}_{\SO}(V^{(l)}, V^{(1)}) = \{0\}$ for all $l \neq 1$. For the nonlinear orbit--stabilizer statement, let $P$ be invariant under a pure-rotation subgroup $G_P \subset \SO$ (up to atom permutation) and let $f^{(l)}$ be any permutation-invariant, $\SO$-equivariant map. Then $D^{(l)}(g) f^{(l)}(P) = f^{(l)}(g \cdot P) = f^{(l)}(P)$ for every $g \in G_P$, so $f^{(l)}(P) \in (V^{(l)})^{G_P}$. For any pure-rotation subgroup lacking a common fixed axis in $\R^3$---specifically dihedral groups $D_n\ (n \ge 2)$ and polyhedral groups $T, O$ (the proper rotational subgroups of $D_{nh}, T_d, O_h$)---$(V^{(1)})^{G_P} = \{0\}$, forcing $f^{(1)}(P) \equiv 0$. For a single cyclic group $C_n\ (n \ge 2)$ about axis $e_z$, $(V^{(1)})^{C_n} = \operatorname{span}(e_z)$, so every $l=1$ output channel is collinear with $e_z$; its rotation Gram matrix $M(v^{(1)}) \propto I_3 - e_z e_z^\top$ is a \textbf{rank-2 Gram matrix (corank 1)}, leaving axial rotations about $e_z$ unobservable from $l=1$ alone. Conversely, higher irreps contain nontrivial $G_P$-invariant vectors (e.g., $l=2$ for $C_n, D_n$; $l=3$ for $T$; $l=4$ for $O$).

\subsection{Proof of Theorem~1 (Right-Invariant Spatial-Frame Derivation)}
\label{sec:si_thm1}

Let $R(\Delta\boldsymbol{\omega}) = \exp(\Delta\boldsymbol{\omega} \cdot \mathbf{E}) R$ be a \emph{right-invariant} (spatial-frame) perturbation around $R \in \SO$, and let $u_c^{(l)} = D^{(l)}(R)\hat{w}_c^{(l)}$. Expanding $D^{(l)}(\exp(\Delta\boldsymbol{\omega}\cdot\mathbf{E})) = I + \sum_a \Delta\omega_a L_a^{(l)} + \frac{1}{2}\sum_{a,b} \Delta\omega_a \Delta\omega_b L_a^{(l)} L_b^{(l)} + O(\|\Delta\boldsymbol{\omega}\|^3)$, the residual $r_c^{(l)}(\Delta\boldsymbol{\omega}) = D^{(l)}(R(\Delta\boldsymbol{\omega}))\hat{w}_c^{(l)} - \hat{v}_c^{(l)}$ has Jacobian columns $J_{c,a}^{(l)} = L_a^{(l)} u_c^{(l)}$. Differentiating $E(R(\Delta\boldsymbol{\omega})) = \frac{1}{2}\sum_{l,c}\alpha_{l,c}\|r_c^{(l)}(\Delta\boldsymbol{\omega})\|_2^2$ at $\Delta\boldsymbol{\omega} = 0$ yields:
\begin{align}
    g_a(R) &= \sum_{l,c} \alpha_{l,c} (L_a^{(l)} u_c^{(l)})^\top (u_c^{(l)} - \hat{v}_c^{(l)}) = -\sum_{l,c} \alpha_{l,c} (L_a^{(l)} u_c^{(l)})^\top \hat{v}_c^{(l)}, \label{eq:si_grad}\\
    \left(\nabla^2 E(R)\right)_{ab} &= \underbrace{\sum_{l,c} \alpha_{l,c} (L_a^{(l)} u_c^{(l)})^\top (L_b^{(l)} u_c^{(l)})}_{H_{ab}(R) = \sum_{l,c}\alpha_{l,c} M_{ab}(u_c^{(l)})} + \underbrace{\frac{1}{2}\sum_{l,c} \alpha_{l,c} \left((L_a^{(l)} L_b^{(l)} + L_b^{(l)} L_a^{(l)}) u_c^{(l)}\right)^\top (u_c^{(l)} - \hat{v}_c^{(l)})}_{H_{\mathrm{res},ab}(R)}, \label{eq:si_hess}
\end{align}
where Eq.~\eqref{eq:si_vanish} eliminates $(L_a^{(l)} u_c^{(l)})^\top u_c^{(l)} = 0$. The Gauss--Newton Hessian $H(R)$ is always positive semi-definite and equals $\nabla^2 E(R)$ at zero residual ($u_c^{(l)} = \hat{v}_c^{(l)}$). Under idealized independent isotropic tangent Gaussian noise $\boldsymbol{\epsilon}_c^{(l)} \sim \mathcal{N}(0, (\sigma^2/\alpha_{l,c}) P_{T_{u_c^{(l)}} S^{2l}})$ (noting $L_a^{(l)} u_c^{(l)} \in T_{u_c^{(l)}} S^{2l}$), the Fisher information matrix at $R^*$ is $\mathcal{I}(R^*) = \sigma^{-2} H(R^*)$, giving $\operatorname{Cov}(\Delta\boldsymbol{\omega}) \succeq \sigma^2 H(R^*)^{-1}$.

\subsection{Proof of Remark~3 ($H(R) = R H_0 R^\top$ Covariance and Constant-Hessian Body-Frame Solver)}
\label{sec:si_rem3}

Substituting $u_c^{(l)} = D^{(l)}(R^{(t)})\hat{w}_c^{(l)}$ into Eq.~\eqref{eq:si_hess} and invoking Eq.~\eqref{eq:si_cov} directly yields
\begin{equation}
    H(R^{(t)}) = \sum_{l,c} \alpha_{l,c} M(D^{(l)}(R^{(t)})\hat{w}_c^{(l)}) = R^{(t)} \left(\sum_{l,c}\alpha_{l,c} M(\hat{w}_c^{(l)})\right) (R^{(t)})^\top = R^{(t)} H_0 (R^{(t)})^\top.
    \label{eq:si_h0_cov}
\end{equation}
By orthogonality of $R^{(t)}$, $\Tr((H(R^{(t)}) + \epsilon I_3)^{-1}) = \Tr((H_0 + \epsilon I_3)^{-1})$ and $\det(3H(R^{(t)})/\Tr(H(R^{(t)})) + \epsilon I_3) = \det(3H_0/\Tr(H_0) + \epsilon I_3)$, proving consequences (1) and (2) of Remark~3.

For consequence (3), switching to the \emph{left-invariant} (body-frame) update $R^{(t+1)} = R^{(t)} \exp(\Delta\boldsymbol{\omega}_{\mathrm{body}}^{(t)} \cdot \mathbf{E})$ with $\Delta\boldsymbol{\omega}_{\mathrm{body}} = (R^{(t)})^\top \Delta\boldsymbol{\omega}_{\mathrm{sp}}$ gives Jacobian columns $D^{(l)}(R^{(t)}) L_a^{(l)} \hat{w}_c^{(l)}$. By orthogonality of $D^{(l)}(R^{(t)})$:
\begin{align}
    H_{\mathrm{body},ab} &= \sum_{l,c} \alpha_{l,c} (D^{(l)}(R^{(t)}) L_a^{(l)} \hat{w}_c^{(l)})^\top (D^{(l)}(R^{(t)}) L_b^{(l)} \hat{w}_c^{(l)}) = H_{0,ab}, \label{eq:si_body_h}\\
    g_{\mathrm{body},a}^{(t)} &= -\sum_{l,c} \alpha_{l,c} (L_a^{(l)} \hat{w}_c^{(l)})^\top \left(D^{(l)}(R^{(t)})^\top \hat{v}_c^{(l)}\right) = \left((R^{(t)})^\top g_{\mathrm{sp}}^{(t)}\right)_a. \label{eq:si_body_g}
\end{align}
Hence $\Delta\boldsymbol{\omega}_{\mathrm{body}}^{(t)} = -(H_0 + \lambda_{\mathrm{LM}} I_3)^{-1} g_{\mathrm{body}}^{(t)} = (R^{(t)})^\top \Delta\boldsymbol{\omega}_{\mathrm{sp}}^{(t)}$, requiring only one computation and inversion of $H_0$ per molecule.

\subsection{Gauss--Newton Implicit Differentiation (GN-IFT) Derivation}
\label{sec:si_gnift}

Differentiating the stationary condition $g(R^*(\theta); \theta) = 0$ on $\SO$ gives the exact implicit derivative
\begin{equation}
    \frac{\partial \boldsymbol{\omega}^*}{\partial \theta} = -\left(\nabla^2 E(R^*)\right)^{-1} \frac{\partial g(R^*; \theta)}{\partial \theta} = -\left(H(R^*) + H_{\mathrm{res}}(R^*)\right)^{-1} \frac{\partial g(R^*; \theta)}{\partial \theta}.
    \label{eq:si_exact_ift}
\end{equation}
When cross-scaffold residuals $u_c^{(l)} - \hat{v}_c^{(l)}$ are nonzero, $H_{\mathrm{res}}(R^*)$ (Eq.~\ref{eq:si_hess}) can be indefinite. GN-IFT replaces $\nabla^2 E(R^*)$ with the positive-definite damped Gauss--Newton Hessian $H(R^{(T)}) + \lambda_{\mathrm{LM}}^{(T)} I_3$, guaranteeing well-conditioned $O(1)$-memory backpropagation.

\subsection{Proof of Theorem~2 (Single-Channel Stratification and $l=2$ Frobenius Constancy)}
\label{sec:si_thm2}

\begin{itemize}
    \item \textbf{$l = 1$:} For $v \in S^2 \subset \R^3$, $L_a^{(1)} v = e_a \times v$, so $M(v) = I_3 - v v^\top$ has eigenvalues $(0, 1, 1)$ everywhere on $S^2$ ($\kappa \equiv \infty$).
    \item \textbf{$l = 2$:} Every real $v^{(2)} \in S^4 \subset \R^5$ corresponds to a real symmetric traceless $3\times 3$ matrix $Q$ with $\Tr(Q^2) = 1$. Diagonalizing $Q = \diag(q_1, q_2, q_3)$ ($q_1+q_2+q_3=0$, $\sum q_i^2 = 1$) via Eq.~\eqref{eq:si_cov} yields $M(v^{(2)}) = 2\diag((q_2-q_3)^2, (q_3-q_1)^2, (q_1-q_2)^2)$. Since $\sum_{i<j}(q_i-q_j)^2 = 3$ and $\sum_{i<j}(q_i-q_j)^4 = \frac{9}{2}$,
    \begin{equation}
        \Tr(M^2) = 4\sum_{i<j}(q_i-q_j)^4 = 18 \implies \|M(v^{(2)}) - 2I_3\|_F^2 = \Tr(M^2) - 4\Tr(M) + 12 = 18 - 24 + 12 = 6.
        \label{eq:si_frob_proof}
    \end{equation}
    By degree-4 homogeneity, $\|M(v^{(2)}) - 2\|v^{(2)}\|_2^2 I_3\|_F^2 \equiv 6\|v^{(2)}\|_2^4$ for all $v^{(2)} \in \R^5$. Minimizing $\kappa = \lambda_3/\lambda_1$ subject to $\sum\lambda_i = 6$ and $\sum\lambda_i^2 = 18$ uniquely gives biaxial $\lambda = (1, 1, 4)$ ($\kappa_{\min} = 4$), whereas uniaxial states give $\lambda = (0, 3, 3)$ ($\kappa = \infty$).
    \item \textbf{$l = 3, 4$ (and $T/O/I$-invariant degrees):} Direct evaluation gives $M(v^{(3)}) = 4 I_3$ ($\kappa=1$) for $Y_{3,-2} \propto xyz$ ($T$-invariant) and $M(v^{(4)}) = \frac{20}{3} I_3$ ($\kappa=1$) for $Y_{4,0} + \sqrt{5/7}\,Y_{4,4}$ ($O$-invariant). More generally, by Schur's lemma applied to any irreducible polyhedral subgroup $G \in \{T, O, I\} \subset \SO$, any unit real harmonic invariant under $G$ has a $G$-invariant $3\times 3$ Gram matrix, which must be scalar ($\kappa = 1$).
\end{itemize}

% ==============================================================================
% SECTION S2: HYPERPARAMETERS & 28D FEATURE INVENTORY (TABLE S1)
% ==============================================================================
\clearpage
\section{Architecture, 28D Feature Inventory, and Hyperparameter Summary}
\label{sec:si_methods_table}

\begin{table}[htbp]
\centering
\caption{\textbf{Master summary of datasets, splits, hidden irreps, cutoffs, optimization schedules, and model-selection rules across all benchmarks.}}
\label{tab:si_hyperparams}
\footnotesize
\setlength{\tabcolsep}{3.0pt}
\resizebox{\textwidth}{!}{%
\begin{tabular}{@{}llllll@{}}
\toprule
Benchmark & Split / Overlap Control & Encoder Irreps & Cutoffs / Features & Optimizer, BS, WD, Epochs & Selection / Eval \\
\midrule
QM9 Controls & 3,000 train / 2,000 unseen (9--29 atoms, $\sigma\!=\!0.08$) & 2L TFN: \texttt{12x0e+8x1o+6x2e+4x3o+2x4e} (103k) & $k_{\mathrm{NN}}\!=\!8$, geom-only & AdamW $2.5\text{e-}3$, BS 64--128, WD $10^{-4}$, 25 ep (50 ep wide) & Final ep, 5 seeds \\
3-Backbones & Same QM9 split (TFN / Equiformer-3D / MACE) & $l_{\max}\!=\!3$, 158k--207k (+174 head) & $k_{\mathrm{NN}}\!=\!8$, geom-only & AdamW $2.5\text{e-}3$, BS 128, WD $10^{-4}$, 25 ep & Final ep, 2,000 test \\
PoseBusters-424 & 337 train / 87 test (0\% SMILES, Tan $\le 0.368$) & 2L BioGNN: \texttt{24x0e+10x1o+10x2e+10x3o} (245k) & $k\!=\!10$, $r_{\max}\!=\!3.0$ (norm), 10 elem & AdamW $2.5\text{e-}3$, BS 32, WD $10^{-4}$, 55 ep & Final ep, 3 seeds, 435 trials \\
LOBSTER~2024 & 233/35/76 Pfams (75 in 2,000-pair sample; 132 ens) & 2L PharmGNN: \texttt{24x0e+8x1o+8x2e+8x3o} $\to$ \texttt{24x0e+16x\{1o,2e,3o\}} (205k) & $k\!=\!10$, $r_{\max}\!=\!6.0$~\AA{}, 28D$^a$, drop 0.12 & AdamW $2.0\text{e-}3$, BS 64, WD $5\!\times\!10^{-4}$, 20 ep, 20k pairs/ep, $\lambda_{\mathrm{ESP}}\!=\!0.18, \lambda_{\mathrm{CT}}\!=\!0.65$ & Best val Combo/RotMed, 3 seeds \\
\bottomrule
\end{tabular}%
}
\vspace{2pt}
\begin{flushleft}
\scriptsize $^a$\textbf{Itemized 28D LOBSTER~2024 Ligand Atom Features (zero RDKit stereochemical/chiral-center tags):} dims 0--9: heavy-atom element one-hot (C, N, O, F, P, S, Cl, Br, I, Other); dims 10--15: 6 RDKit pharmacophore flags (H-bond donor, H-bond acceptor, aromatic, hydrophobic, positively ionizable, negatively ionizable); dims 16--23: 8 topological/electronic indicators (heavy-atom degree, aromaticity, ring membership, formal charge, $sp$/$sp^2$/$sp^3$/other hybridization); dims 24--27: 4 continuous 2D atomic physicochemical contributions (\texttt{\_GasteigerCharge} computed with temporary Hs, Wildman--Crippen atomic $\log P/2$ and $\mathrm{MR}/10$ via \texttt{Crippen.\_GetAtomContribs}, and atomic TPSA$/30$ via \texttt{rdMolDescriptors.\_CalcTPSAContribs}). Cross-split maximum Morgan Tanimoto (792 unseen test ligands vs.\ 2,107 training ligands): median $0.311$, mean $0.346$, 90th percentile $0.506$, 95th percentile $0.600$ ($79.3\% < 0.4$, $97.9\% < 0.7$).
\end{flushleft}
\end{table}

% ==============================================================================
% SECTION S3: COMPLETE QUANTITATIVE TABLES (S2 - S5)
% ==============================================================================
\section{Complete Quantitative Tables}
\label{sec:si_tables}

\begin{table}[htbp]
\centering
\caption{\textbf{QM9 first-order RGD step-size sensitivity, test-time unrolling ($T_{\mathrm{eval}}$), A100-40GB CUDA batch amortization, and Remark~3 body-frame constant-$H_0$ head speedup (RTX~3090).}}
\label{tab:si_rgd_latency}
\footnotesize
\setlength{\tabcolsep}{3.5pt}
\resizebox{\textwidth}{!}{%
\begin{tabular}{@{}lrrrr|lrrrr@{}}
\toprule
\multicolumn{5}{c}{\textbf{Panel A: RGD vs.\ MOGN Stability (A100, Seed 0)}} & \multicolumn{5}{c}{\textbf{Panel B: A100 E2E Latency (ms\,mol$^{-1}$)}} \\
\cmidrule(lr){1-5}\cmidrule(lr){6-10}
Solver / Setting & Mean ($^\circ$) & Med ($^\circ$) & $<5^\circ$ & $<10^\circ$ & Method & $\mathrm{BS}=1$ & $\mathrm{BS}=32$ & $\mathrm{BS}=64$ & $\mathrm{BS}=128$ \\
\midrule
RGD ($T=2$, $\eta=0.05$) & 10.58 & 5.89 & 38.2\% & 82.1\% & Kabsch ($l=1$) & 22.90 & 0.743 & 0.456 & 0.393 \\
RGD ($T=2$, $\eta=0.15$) & 12.02 & 7.94 & 20.4\% & 67.8\% & RGD ($l=1..3$, $T=2$) & 47.36 & 1.453 & 0.791 & 0.562 \\
RGD ($T=2$, $\eta=0.30$) & 21.78 & 17.17 & 0.9\% & 11.2\% & MOGN ($l=1..3$, $T=2$) & 50.49 & 1.536 & 0.837 & 0.586 \\
RGD ($T=3$, $\eta=0.30$) & 24.25 & 19.24 & 0.6\% & 6.6\% & MOGN ($T=2 + O_{24}$) & 464.60 & 13.959 & 7.096 & 3.560 \\
\midrule
MOGN ($T_{\mathrm{eval}}=1$) & 13.42 & 7.12 & 30.1\% & 69.7\% & \multicolumn{5}{l}{\textbf{Panel C: Remark~3 Body-$H_0$ Head Speedup (RTX~3090)}} \\
MOGN ($T_{\mathrm{eval}}=2$) & 11.02 & 5.89 & 40.0\% & 83.4\% & $T=2$ Spatial $\to H_0$ & 17.99$\to$16.04 & 0.537$\to$0.476 & 0.270$\to$0.238 & 0.146$\to$0.130 \\
MOGN ($T_{\mathrm{eval}}=3$) & 10.48 & 5.66 & 41.4\% & 86.6\% & $T=5$ Spatial $\to H_0$ & 44.64$\to$38.09 & 1.366$\to$1.137 & 0.682$\to$0.568 & 0.370$\to$0.313 \\
MOGN ($T_{\mathrm{eval}}=5$) & 10.29 & 5.57 & 42.9\% & 87.4\% & $O_{24}$ Spatial $\to H_0$ & 273.8$\to$262.0 & 8.188$\to$7.816 & 4.096$\to$3.908 & 2.268$\to$2.163 \\
MOGN ($T_{\mathrm{eval}}=10$) & 10.24 & 5.57 & 42.9\% & 87.7\% & Speedup ($T=2 / T=5$) & $1.12\times / 1.17\times$ & $1.13\times / 1.20\times$ & $1.13\times / 1.20\times$ & $1.12\times / 1.18\times$ \\
\bottomrule
\end{tabular}%
}
\end{table}

\begin{table}[htbp]
\centering
\caption{\textbf{Three-seed zero-leakage PoseBusters-424 ligand-only rotation recovery ($337$ train / $87$ unseen test complexes $\times 5 = 435$ trials, $\sigma=0.25$~\AA{}, 0\% SMILES overlap, max cross-split Tanimoto $0.368$) including a matched probabilistic Matrix--Fisher head.}}
\label{tab:si_pb424}
\footnotesize
\resizebox{\textwidth}{!}{%
\begin{tabular}{@{}lrrrrrr@{}}
\toprule
Method & Params & Mean (\AA{}) & Med (\AA{}) & $<1$~\AA{} (\%) & $<2$~\AA{} (\%) & RotMed ($^\circ$) \\
\midrule
BioGNN + Kabsch ($l=1$) & 244,929 & 0.884 & 0.649 & $73.0 \pm 1.3$ & $92.6 \pm 0.9$ & 13.23 \\
BioGNN + Matrix--Fisher (Prob.\ $SO(3)$)$^a$ & 244,945 & 0.945 & 0.656 & $68.7 \pm 3.3$ & $90.9 \pm 1.9$ & 13.96 \\
BioGNN + MOGN ($l=1$ ctrl, Direct / $+O_{24}$) & 245,017 & 1.096 / 1.147 & 0.821 / 0.835 & $59.5 \pm 2.5$ / 58.5 & $88.7 \pm 1.8$ / 87.3 & 16.40 / 16.61 \\
BioGNN + MOGN ($l=1..3$ + Gram, Direct) & 245,193 & 0.504 & 0.298 & $93.6 \pm 0.2$ & $96.1 \pm 0.7$ & 5.86 \\
\textbf{BioGNN + MOGN ($l=1..3$ + Gram + $O_{24}$)} & \textbf{245,193} & \textbf{0.370} & \textbf{0.278} & $\mathbf{98.0 \pm 0.1}$ & $\mathbf{99.0 \pm 0.3}$ & \textbf{5.62} \\
\midrule
Classical PCA-4way + Chamfer / + ICP & --- & 0.363 / 0.212 & 0.189 / 0.121 & 94.3 / 95.9 & 97.5 / 98.6 & 4.80 / 2.57 \\
\bottomrule
\end{tabular}%
}
\vspace{2pt}
\begin{flushleft}
\scriptsize $^a$Matrix--Fisher provides calibrated 95\% angular interval coverage ($94.4\%$, $\mathrm{NLL} = -5.48 \pm 0.08$) at the accuracy of an $l=1$ parameterization. For training-free error ranking on ill-conditioned \texttt{MOGN $l=1$ ctrl}, $\sqrt{E(R^*)\Tr(H^{-1})}$ improves Spearman $\rho_{\mathrm{deg}}$ over energy-only across all 3 seeds ($0.319 \to 0.443$, Fig.~S1b).
\end{flushleft}
\end{table}

\begin{table}[htbp]
\centering
\caption{\textbf{Complete 3-seed unseen-Pfam LOBSTER~2024 stratified results with start-budget sweep ($k \in \{1, 2, 4, 8, 24\}$ single-conformer; $k \in \{1, 2, 4, 6, 24\}$/conf flexible), synchronized timings (all GPU entries on a single RTX~3090), centroid errors, joint $<30^\circ\ \&\ <2$~\AA{} success, cluster-bootstrap 95\% CIs, and $\OO$ chirality vs.\ \texttt{ROCS-Grad-24}.}}
\label{tab:si_lobster_full}
\footnotesize
\setlength{\tabcolsep}{2.5pt}
\resizebox{\textwidth}{!}{%
\begin{tabular}{@{}llrrrrrrrr@{}}
\toprule
Regime & Method & All $<0.7$ & Mod $<0.4$ & Hard $<0.3$ & All / Hard RotMed & $t_{\mathrm{err}}$ (\AA{}) & $<30^\circ$ / Joint (\%) & Latency (ms) & Device \\
\midrule
\multirow{14}{*}{Crystal} & Crystal-Pose Ref.\ (Raw / Centered) & 0.905 / 0.749 & 0.780 / 0.638 & 0.725 / 0.597 & $0.0^\circ / 0.0^\circ$ & 0.000 & 100 / 100 & --- & --- \\
 & PCA-4way (Combo, $SO(3)$) & 0.816 & 0.729 & 0.706 & $48.1^\circ / 83.1^\circ$ & --- & 39.2 / --- & 0.70 & 1T CPU \\
 & CPU Crippen-O3A / MMFF94-O3A ($\SE$) & 0.988 / 1.001 & 0.862 / 0.877 & 0.809 / 0.824 & $16.3^\circ / 13.8^\circ$ (All) & --- & 59.5 / 61.9 ($<30^\circ$) & 10.65 / 20.85 & 1T CPU \\
 & $\SE$-ESP-Kabsch ($l=1$, Pure Neural) & $0.617 \pm 0.007$ & 0.513 & 0.477 & $47.9^\circ / 76.1^\circ$ & --- & 35.6 / --- & 0.94 & GPU \\
 & $\SE$-ESP-Kabsch ($l=1$) + Smooth $\SE$ (8) & $1.084 \pm 0.001$ & 0.975 & 0.930 & $12.9^\circ / 28.8^\circ$ & --- & 63.5 / --- & --- & GPU \\
 & ROCS-Grad-1 / -2 (Nested $O_{24}$) & 1.031 / 1.046 & 0.926 / 0.941 & 0.881 / 0.896 & $27.9^\circ / 21.9^\circ$ (All) & 0.919 / 0.835 & 49.4 / 52.1 (Joint) & 2.25 / 2.26 & GPU \\
 & ROCS-Grad-4 (Klein $D_2$) & 1.067 & 0.958 & 0.912 & $15.8^\circ / 55.2^\circ$ & 0.774 & 57.6 / 56.9 & 2.27 & GPU \\
 & ROCS-Grad-8 (Nested $O_{24}$) & 1.078 & 0.970 & 0.923 & $13.8^\circ / 38.0^\circ$ & 0.720 & 61.1 / 60.2 & 2.27 & GPU \\
 & ROCS-Grad-24 (Full $O_{24}$) & 1.088 & 0.980 & 0.935 & $12.6^\circ / 26.3^\circ$ & 0.682 & 64.7 / 63.7 & 2.27 & GPU \\
 & $\SE$-ESP-MOGN (Pure Neural $O_{24}$) & $0.816 \pm 0.006$ & 0.706 & 0.667 & $19.2^\circ / 42.9^\circ$ & 1.297 & 58.8 / 53.3 & 7.96 & GPU \\
 & $\SE$-ESP-MOGN + Smooth $\SE$ (Top-1) & $1.025 \pm 0.002$ & 0.910 & 0.860 & $22.5^\circ / 79.7^\circ$ & 0.841 & 53.4 / 52.4 & 10.17 & GPU \\
 & $\SE$-ESP-MOGN + Smooth $\SE$ (Top-2) & $1.060 \pm 0.001$ & 0.947 & 0.900 & $15.0^\circ / 41.3^\circ$ & 0.746 & 59.8 / 58.9 & 10.18 & GPU \\
 & $\SE$-ESP-MOGN + Smooth $\SE$ (Top-4) & $1.079 \pm 0.000$ & 0.969 & 0.923 & $12.8^\circ / 27.7^\circ$ & 0.703 & 63.7 / 62.9 & 10.18 & GPU \\
 & \textbf{$\SE$-ESP-MOGN + Smooth $\SE$ (Top-8)} & $\mathbf{1.087 \pm 0.000}$ & \textbf{0.979} & \textbf{0.933} & $\mathbf{12.0^\circ / 25.4^\circ}$ & \textbf{0.683} & \textbf{64.8 / 64.1} & 10.19$^a$ & GPU \\
\midrule
\multirow{11}{*}{ETKDG $K=1$} & PCA-4way (Combo, $SO(3)$) & 0.712 & 0.674 & 0.661 & $97.5^\circ / 116.5^\circ$ & --- & 23.9 / --- & 0.70 & 1T CPU \\
 & CPU Crippen-O3A (Native $\SE$) & 0.806 & 0.744 & 0.714 & $74.8^\circ / 99.3^\circ$ & --- & 26.8 / --- & 10.65 & 1T CPU \\
 & $\SE$-ESP-Kabsch ($l=1$, Pure Neural) & $0.503 \pm 0.009$ & 0.454 & 0.434 & $76.7^\circ / 97.1^\circ$ & --- & 18.5 / --- & 0.94 & GPU \\
 & $\SE$-ESP-Kabsch ($l=1$) + Smooth $\SE$ (8) & $0.929 \pm 0.000$ & 0.875 & 0.850 & $63.3^\circ / 94.9^\circ$ & --- & 34.9 / --- & --- & GPU \\
 & ROCS-Grad-1 / -2 (Nested $O_{24}$) & 0.879 / 0.893 & 0.829 / 0.842 & 0.808 / 0.820 & $94.7^\circ / 91.5^\circ$ (All) & 1.204 / 1.146 & 27.6 / 29.2 (Joint) & 2.25 / 2.26 & GPU \\
 & ROCS-Grad-4 (Klein $D_2$) & 0.913 & 0.861 & 0.837 & $79.6^\circ / 105.5^\circ$ & 1.100 & 32.6 / 31.9 & 2.27 & GPU \\
 & ROCS-Grad-8 (Nested $O_{24}$) & 0.925 & 0.872 & 0.848 & $68.4^\circ / 98.7^\circ$ & 1.071 & 34.7 / 33.9 & 2.27 & GPU \\
 & ROCS-Grad-24 (Full $O_{24}$) & 0.935 & 0.882 & 0.857 & $63.0^\circ / 95.1^\circ$ & 1.048 & 35.3 / 34.4 & 2.27 & GPU \\
 & $\SE$-ESP-MOGN (Pure Neural $O_{24}$) & $0.655 \pm 0.009$ & 0.603 & 0.584 & $81.1^\circ / 104.4^\circ$ & 1.375 & 27.8 / 25.4 & 7.96 & GPU \\
 & $\SE$-ESP-MOGN + Smooth $\SE$ (Top-2 / Top-4) & 0.900 / 0.922 & 0.844 / 0.867 & 0.820 / 0.842 & $71.0^\circ / 65.2^\circ$ (All) & 1.100 / 1.068 & 32.2 / 33.9 (Joint) & 10.18 / 10.18 & GPU \\
 & \textbf{$\SE$-ESP-MOGN + Smooth $\SE$ (Top-8)} & $\mathbf{0.932 \pm 0.001}$ & \textbf{0.878} & \textbf{0.853} & $\mathbf{62.6^\circ / 92.5^\circ}$ & \textbf{1.044} & \textbf{35.6 / 34.7} & 10.19$^a$ & GPU \\
\midrule
\multirow{13}{*}{Flex $K=10$} & PCA-4way (Combo) & 0.802 & 0.748 & 0.729 & $80.2^\circ / 108.7^\circ$ & --- & 29.4 / --- & 2.69 & GPU \\
 & CPU Crippen-O3A (Native $\SE$) & 0.941 & 0.863 & 0.828 & $47.7^\circ / 76.1^\circ$ & --- & 38.7 / --- & 132.7 / 9.66 & 1T / 16T CPU \\
 & $\SE$-ESP-Kabsch ($l=1$, Pure Neural) & $0.633 \pm 0.006$ & 0.567 & 0.541 & $61.1^\circ / 87.2^\circ$ & --- & 27.3 / --- & --- & GPU \\
 & $\SE$-ESP-Kabsch ($l=1$) + Smooth $\SE$ (6/conf) & $1.017 \pm 0.001$ & 0.947 & 0.915 & $42.3^\circ / 76.4^\circ$ & --- & 43.5 / --- & --- & GPU \\
 & ROCS-Grad-1 / -2/conf (Nested $O_{24}$) & 0.988 / 0.996 & 0.920 / 0.928 & 0.890 / 0.898 & $59.4^\circ / 53.6^\circ$ (All) & 1.052 / 1.023 & 37.2 / 38.5 (Joint) & 13.7 / 13.7$^a$ & GPU \\
 & ROCS-Grad-4/conf (Klein $D_2$) & 1.009 & 0.940 & 0.910 & $46.7^\circ / 82.7^\circ$ & 0.946 & 41.4 / 40.6 & 13.7$^a$ & GPU \\
 & ROCS-Grad-6/conf (Nested $O_{24}$) & 1.013 & 0.944 & 0.913 & $44.9^\circ / 82.3^\circ$ & 0.938 & 42.5 / 41.8 & 13.7$^a$ & GPU \\
 & ROCS-Grad-24/conf (Full $O_{24}$, 25 st.) & 1.023 & 0.954 & 0.923 & $42.1^\circ / 75.5^\circ$ & 0.912 & 43.7 / 43.0 & 13.7$^a$ & GPU \\
 & $\SE$-ESP-MOGN (Pure Neural $K=10$) & $0.786 \pm 0.008$ & 0.718 & 0.692 & $49.7^\circ / 82.7^\circ$ & --- & 37.8 / --- & 128.3 & GPU \\
 & $\SE$-ESP-MOGN + Smooth $\SE$ (1/conf) & $0.990 \pm 0.003$ & 0.916 & 0.884 & $47.0^\circ / 80.8^\circ$ & 0.973 & 41.2 / 40.2 & 161.6 & GPU \\
 & $\SE$-ESP-MOGN + Smooth $\SE$ (2/conf) & $1.008 \pm 0.002$ & 0.937 & 0.904 & $43.5^\circ / 76.6^\circ$ & 0.929 & 43.0 / 41.9 & 161.7 & GPU \\
 & $\SE$-ESP-MOGN + Smooth $\SE$ (4/conf) & $1.018 \pm 0.001$ & 0.948 & 0.916 & $41.0^\circ / 72.9^\circ$ & 0.913 & 43.9 / 43.0 & 161.9 & GPU \\
 & \textbf{$\SE$-ESP-MOGN + Smooth $\SE$ (6/conf)} & $\mathbf{1.022 \pm 0.001}$ & \textbf{0.952} & \textbf{0.921} & $\mathbf{41.3^\circ / 73.0^\circ}$ & \textbf{0.905} & \textbf{43.9 / 43.1} & 162.1$^a$ & GPU \\
\bottomrule
\end{tabular}%
}
\vspace{3pt}
\begin{flushleft}
\scriptsize $^a$Synchronized GPU timings (median-of-7 after warmup, $\mathrm{BS}=64$ single-conformer; $\mathrm{BS}=32$ Flex $K=10$): Crystal \texttt{ROCS-Grad-$k$} is kernel-launch-bound at $2.25$--$2.27\text{ ms}\,\text{pair}^{-1}$ across $k=1..24$; Flex $K=10$ \texttt{ROCS-Grad-$k$} (25 steps, 7.14 mean confs) takes $13.7\text{ ms}$ GPU-resident ($32$--$35\text{ ms}$ E2E including host conformer paging). \texttt{MOGN} 3-stage breakdown: Crystal $0.89\text{ ms}$ GNN + $7.08\text{ ms}$ $O_{24}$ + $2.21$--$2.23\text{ ms}$ $\SE = 10.17$--$10.19\text{ ms}$; Flex $K=10$: $6.75\text{ ms}$ GNN + $121.59\text{ ms}$ $O_{24}$ + $33.21$--$33.79\text{ ms}$ $\SE = 161.55$--$162.13\text{ ms}$. Joint metric reports simultaneous crystallographic rotation error $<30^\circ$ and centroid translation error $t_{\mathrm{err}} < 2$~\AA{}.\\[3pt]
\textbf{Paired-Difference Cluster-Bootstrap 95\% CIs (132 Ensembles / 75 Sampled Pfams, $n=2,000$ Pairs):}
Flex $K=10$ \texttt{MOGN $-$ Crippen-O3A}: $\Delta\mathrm{Combo}=+0.0814$ ($[+0.0749,+0.0877]$ ens / $[+0.0748,+0.0872]$ Pfam); $\Delta\mathrm{RotMed}=-6.29^\circ$ ($[-11.98^\circ,-0.74^\circ]$ ens / $[-11.32^\circ,-0.78^\circ]$ Pfam); win rate $95.0\%$ (95\% CI $[94.0\%,96.2\%]$).
Crystal \texttt{MOGN $-$ ROCS-24}: $\Delta\mathrm{Combo}=-0.0016$ ($[-0.0034,+0.0003]$ ens, includes 0); $\Delta\mathrm{RotMed}=-0.63^\circ$ ($[-1.20^\circ,+0.23^\circ]$).\\[3pt]
\textbf{Zero-Retraining $\OO$ Chirality vs.\ Classical 3D Baseline (253 Chiral PDB Ligands / 769 Cross-Scaffold Pairs, 82 Ensembles / 51 Pfams):}
Same-molecule mirror test (3 seeds): AUROC $0.9965 \pm 0.0032$; Dual-Branch $\OO$ Acc.\ $99.93 \pm 0.12\%$ (Proper $99.87\%$, Mirror $100.0\%$); Mirror Pose Med.\ $178.6^\circ \to 2.6^\circ$.
Cross-scaffold co-crystallized enantiomer preference: pure-neural MOGN $72.7 \pm 0.7\%$ (CI $[65.4\%, 77.2\%]$ ens / $[65.9\%, 79.3\%]$ Pfam) vs.\ explicit 3D \texttt{ROCS-Grad-24} $78.7\%$ (CI $[72.0\%, 84.8\%]$ ens / $[71.9\%, 85.4\%]$ Pfam; paired diff $-6.8\%$ [$-11.5\%, -1.6\%$]).
\end{flushleft}
\end{table}

\begin{table}[htbp]
\centering
\caption{\textbf{Forward $\SO$/$\OO$ equivariance (IEEE \texttt{float32}), exact $\OO$ inversion, 28D mirror-identity, and terminal GN-IFT gradient norm $\|g(R^{(T)})\|$ verification on trained \texttt{$\SE$-ESP-MOGN}.}}
\label{tab:si_verify}
\footnotesize
\setlength{\tabcolsep}{4.0pt}
\resizebox{\textwidth}{!}{%
\begin{tabular}{@{}llrrrrr@{}}
\toprule
Verification Test & Scope & $T=0$ / $l=1$ & $T=1$ / $l=2$ & $T=2$ / $l=3$ & $T=3$ / Anchor & $T=5$ / Max Diff \\
\midrule
Random $\SO$ Equivariance Max Error (CPU FP32) & Trained \texttt{PharmGNN} & $3.04 \times 10^{-6}$ & $2.09 \times 10^{-6}$ & $2.98 \times 10^{-6}$ & $4.17 \times 10^{-7}$ & $<3.1 \times 10^{-6}$ \\
Exact $\OO$ Inversion ($P_0 = -I_3$) Max Error & Trained \texttt{PharmGNN} & $0.00 \times 10^0$ & $0.00 \times 10^0$ & $0.00 \times 10^0$ & $0.00 \times 10^0$ & $0.00 \times 10^0$ (Exact) \\
28D Feature Mirror Identity ($\mathbf{r}$ vs.\ $-\mathbf{r}$) & 100 LOBSTER ligands & --- & --- & --- & --- & $0.00 \times 10^0$ \\
Terminal GN-IFT Gradient $\|g(R^{(T)})\|$ (Med / Mean) & 2,000 test pairs & 11.29 / 11.62 & 6.93 / 7.55 & 3.95 / 5.00 & 2.11 / 3.47 & \textbf{0.66 / 1.91} \\
\bottomrule
\end{tabular}%
}
\end{table}

% ==============================================================================
% SECTION S4: SUPPORTING FIGURE (S1)
% ==============================================================================
\clearpage
\section{Supporting Figure}
\label{sec:si_figures}

\begin{figure}[htbp]
    \centering
    \includegraphics[width=\textwidth]{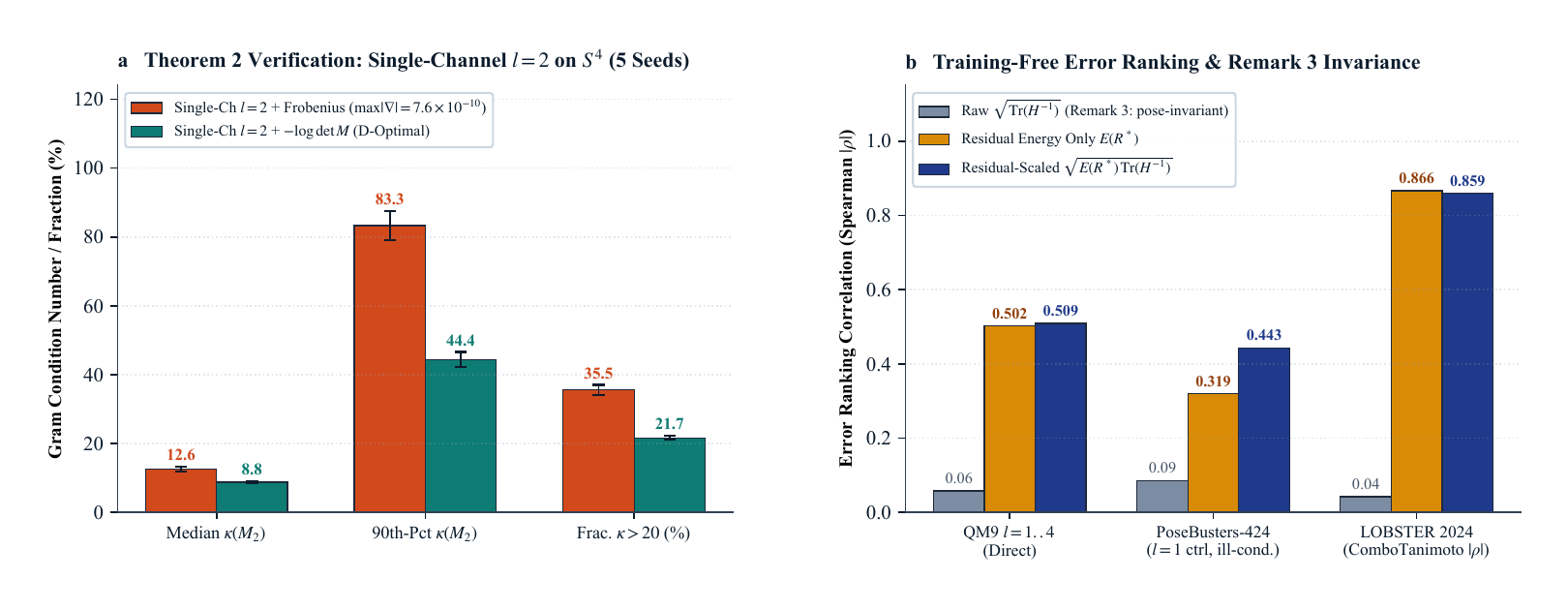}
    \caption{\textbf{Single-channel $l=2$ Frobenius constancy verification and training-free error ranking.}
    \textbf{a}, Five-seed QM9 single-channel $l=2$ verification of Theorem~2: quadratic Frobenius regularization has vanishing tangent gradient on $S^4$ ($\max|\nabla| = 7.6 \times 10^{-10}$), whereas D-optimal $-\log\det M$ reduces 90th-percentile Gram conditioning from $83.3$ to $44.4$ ($p = 8.2 \times 10^{-5}$) and lowers ill-conditioned instances ($\kappa > 20$) from $35.5\%$ to $21.7\%$.
    \textbf{b}, Training-free error ranking across QM9, ill-conditioned PoseBusters-424 ($l=1$ ctrl), and LOBSTER~2024: consistent with Remark~3, raw $\sqrt{\Tr(H^{-1})}$ is strictly independent of target and predicted pose ($|\rho| < 0.09$), whereas residual energy $E(R^*)$ and residual-scaled $\sqrt{E(R^*)\Tr(H^{-1})}$ correlate strongly with unseen alignment error (with $\Tr(H^{-1})$ providing a $+0.124$ $\rho$ guard rail on ill-conditioned $l=1$ outputs).}
    \label{fig:si_singlech_uq}
\end{figure}

\end{document}